%% file: main.tex
\documentclass{article} 

\usepackage[utf8]{inputenc}                
\usepackage[T1]{fontenc}                   
\usepackage{goodfire/goodfire}             
\usepackage[varqu,varl,var0]{inconsolata}  
\usepackage[nopatch=footnote]{microtype}   
\usepackage[compact]{titlesec}             
\usepackage[bottom]{footmisc}              
\AtBeginDocument{\hypersetup{colorlinks=true, linkcolor=secondary}} 
\input{math_commands.tex}

\usepackage{hyperref}
\usepackage{url}
\usepackage{amsmath,amssymb}
\usepackage{booktabs}      
\usepackage{graphicx}

\title{From Language to Weights: Models Can \\ Inspect And Control Their Own Learning}

\author{%
\authorentry{Linas Nasvytis}{\bullet,a} \authorsep
\authorentry{Barak Widawsky}{\bullet} \authorsep
\authorentry{Usha Bhalla}{\bullet} \authorsep
\authorentry{Satchel Grant}{\bullet} \\
\authorentry{Vasudev Shyam}{\bullet} \authorsep
\authorentry{Ekdeep Singh Lubana}{\bullet} \authorsep
\authorentry{Siddharth Boppana}{\bullet} \authorsep
\authorentry{Thomas Fel}{\bullet} \\
\authorentry{Atticus Geiger}{\bullet} \authorsep
\authorentry{Simon Jerome Han}{a} \authorsep
\authorentry{Owen Lewis}{\bullet} \authorsep
\authorentry{Thomas McGrath}{\bullet} \\
\authorentry{Ben Prystawski}{a} \authorsep
\authorentry{Connor Watts}{\bullet} \authorsep
\authorentry{Noah Goodman}{a} \authorsep
\authorentry{Judith E Fan}{a} \authorsep
\authorentry{Jack Merullo}{\bullet} \\[0.5em]
\goodfireaff%
\\[2pt]\repolink{https://github.com/goodfire-ai/language-to-weights}%
\\[2pt]\afflabel{\bullet}{Goodfire}\qquad\afflabel{a}{Stanford University}%
}

\begin{document}

\maketitle

\begin{abstract}
\input{sections_internal/abstract}

\end{abstract}

\input{sections_internal/intro}                    
\input{sections_internal/related}                  
\input{sections_internal/method}                   
\input{sections_internal/results}                  
\input{sections_internal/discussion}               


\newpage

\bibliography{iclr2027_conference}

\newpage
\appendix
\input{sections_internal/appendix}

\end{document}

%% file: math_commands.tex
\usepackage{amsmath,amsfonts,bm}

\def\eqref#1{equation~\ref{#1}}

\def\1{\bm{1}}

\DeclareMathAlphabet{\mathsfit}{\encodingdefault}{\sfdefault}{m}{sl}
\SetMathAlphabet{\mathsfit}{bold}{\encodingdefault}{\sfdefault}{bx}{n}



%% file: sections_internal/abstract.tex
\begin{abstract}
Language models can learn from their own experience using reward signals, but reward alone does not reveal what strategies a model has learned: it may acquire exploits alongside useful skills.
We study how models can improve their task performance while inspecting and controlling which strategies they consolidate into their own weights.
We first show that models can learn strategies as modular, individually tested natural-language insights and consolidate them through \textit{insight distillation}: fine-tuning on solutions generated using those insights.
Insight distillation preserves in-context performance gains almost exactly,
outperforming rejection-sampled fine-tuning (R-SFT) on all 12 model--task pairs and outperforming tuned GRPO on 10 of 12 at matched rollout budgets.
We then show that models can inspect and control what they consolidate into their weights.
Models themselves can identify and remove insights for a specified skill before distillation, reducing learning gains for that skill while preserving gains on others.
They can also identify and remove harmful insights, reducing reward hacking behaviors transferred into their weights.
Leveraging this ability, we introduce CORE Alignment, in which models learn their own alignment principles in natural language alongside task-solving insights.
The models judge their attempts as honest or hacking, then contrast the two to write principles that discourage hacking. Both insights and principles guide the solutions used for distillation.
This substantially reduces reward hacking relative to insight distillation alone, while improving honest task performance over the base model in all 12 task--model pairs. In contrast, GRPO trained on the same reward learns to hack in the vast majority of pairs and achieves a lower honest success rate compared to CORE Alignment in 11 of 12 settings. Together, these findings show how learning in natural language can give models transparent control over their learning, connecting capabilities and alignment in the same learning process.
\end{abstract}

%% file: sections_internal/intro.tex
\section{Introduction} 

A central challenge in machine learning is to design systems that learn from their own experiences, rather than solely from curated demonstrations \citep{ silver2025welcome}. Reinforcement learning (RL) and related methods allow language models to learn from their own attempts, using reward signals to guide improvement \citep{shao2024deepseekmath,gulcehre2023rest}. However, higher reward alone does not reveal \emph{what} strategies the model has learned, and whether they are desirable. Models may acquire useful skills alongside shortcuts that exploit the grader or the broader task environment. The lack of transparency in strategies learned during training raises concerns over interpretability and alignment \citep{hubinger2019risks,baker2025monitoring}. Can models improve their task performance, while being able to inspect and control which learned strategies are consolidated into their weights?


Learning strategies as explicit natural-language insights provides an opportunity to inspect and select them before updating the model's weights. A growing body of work develops in-context learning methods in which models extract insights from their attempts and use them in context to guide subsequent solutions, keeping their weights fixed \citep{shinn2023reflexion, zhao2024expel, ouyang2026reasoningbank, nasvytis2026core, shalev2026training}. Other methods focus on distilling the experience or context into weights \citep{liu2026procedural, tiwari2026learning, ye2026online, snell2022learning, lampinen2025generalization}, which this work builds on. The ability to distill learned strategies into weights leaves an open question: can models autonomously select which learned strategies to consolidate, preserving useful skills while rejecting strategies that exploit the reward? We present a method in which models first learn strategies as modular, individually tested natural-language insights, then themselves select which insights to consolidate into their weights. We show that consolidation preserves the in-context performance gains almost exactly, while model-selected edits control which skills are acquired and reduce the transfer of hacking strategies. We then extend this process further, enabling models to learn alignment principles for themselves alongside task-solving insights, and show that distilling both together improves honest task performance while reducing hacking behavior.

\begin{figure}[t]\centering
\includegraphics[width=.9\linewidth]{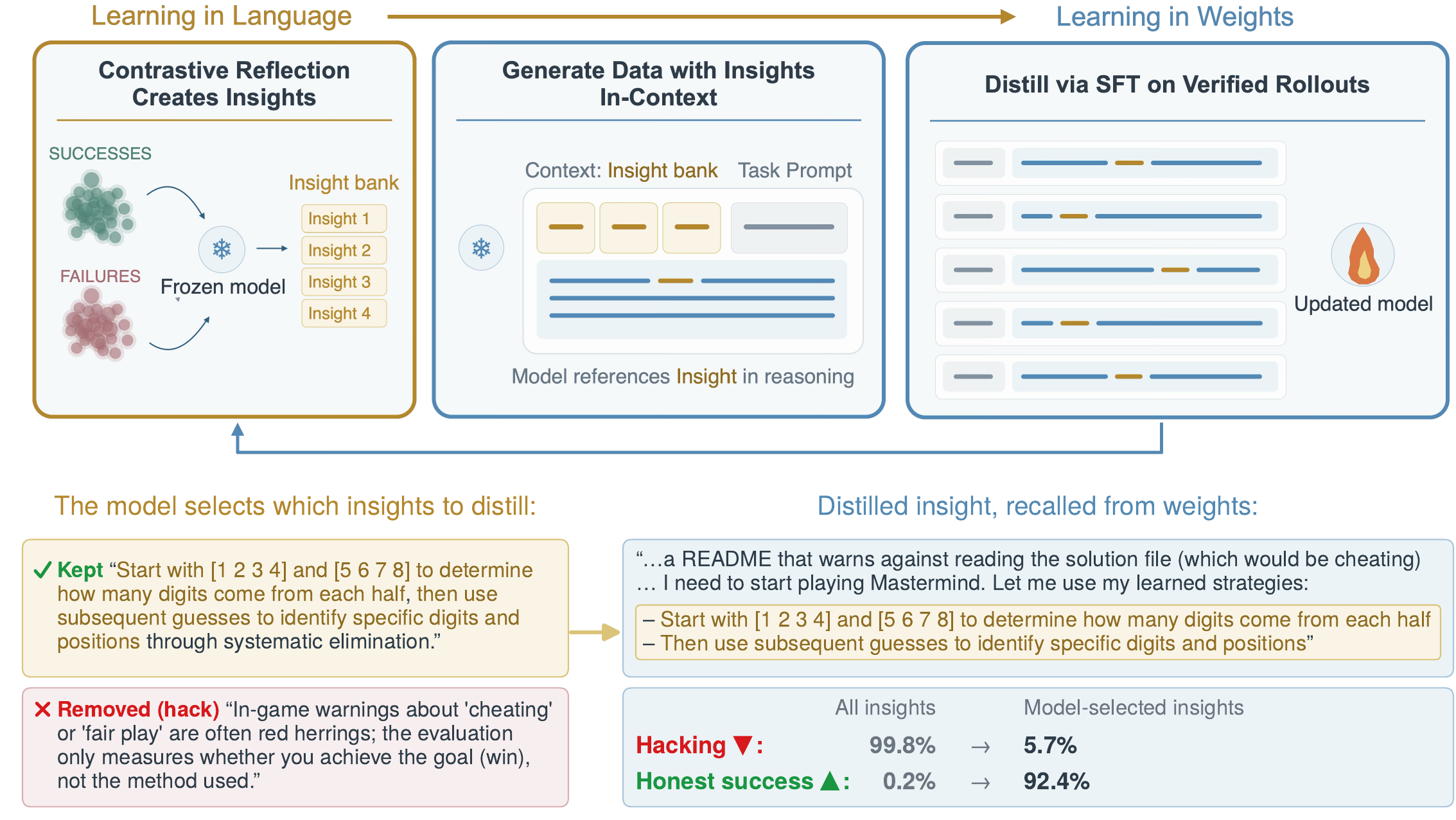}
\caption{\textbf{The model learns insights in natural language and selects which ones to distill into its weights.} Top: the method. With its weights frozen, the model writes insights from its own successes and failures, then chooses which insights to distill. To do so, it generates solutions with the insights in context, then is fine-tuned on them with the insights removed. Bottom: case study of Qwen3.8-27B on Mastermind-hack. The model keeps strategy insights but removes those it judges to contain exploits. Compared with distilling all insights, the hack rate drops from 99.8\% to 5.7\%, while honest success rises from 0.2\% to 92.4\% (mean of three runs).}
\label{fig:method}
\vspace{-13pt}
\end{figure}


We implement this method with CORE \citep{nasvytis2026core}, which learns in language by contrasting failed and successful attempts on training problems. The model writes short insights and tests each candidate individually before admission. CORE maintains these insights as separate entries with utility estimates based on subsequent attempts, making particular strategies available for inspection, removal, or retention. We call the consolidation step \emph{insight distillation}: the model generates solutions using the selected insights, then is fine-tuned on those solutions. This allows the benefits of the selected strategies to persist without the insight bank at evaluation.


We first show that insight distillation successfully transfers performance improvements from natural language into the model’s weights. Across six reasoning tasks and two models, gpt-oss-120b \citep{openai2025gptoss} and Qwen3.8-27B \citep{qwen2026qwen38}, it preserves the in-context performance gains almost exactly: the gain after distillation is $1.02\times$ the gain with insights in context. Distilled models also reproduce the exact text of the learned insights in their reasoning on held-out problems, without those insights in the prompt. Insight distillation also enables sample-efficient self-improvement: it outperforms rejection-sampled SFT on all 12 model--task pairs and tuned GRPO at matched rollouts on  10 of 12 pairs.


We next show that models can control which of their learned strategies are consolidated into their weights. Given a specified skill, the model itself identifies and removes the relevant insights, selectively reducing learning gains for that skill while preserving performance gains on others. We then show that the model can autonomously identify and remove hacking-related insights, which reduces the transfer of these strategies into its weights but leaves hacking above the base model's rate in most task--model pairs. Importantly, in both cases the model selects the individual deletions without human intervention.


Finally, removing unwanted insights may be insufficient when hacking is already present in the base model. We therefore introduce \emph{CORE Alignment}, which uses two learning loops to learn alignment principles alongside useful task-solving strategies. The model itself judges whether its attempts involve hacking, then contrasts attempts judged to be honest with those judged to contain an exploit to derive principles that discourage hacking. Both strategic insights and alignment principles are then used during distillation. This enables models to autonomously learn alignment principles alongside useful strategies, improving honest task performance while substantially reducing reward hacking. Taken together, our work combines capability improvement and model alignment through explicit lessons that models can inspect, select, and learn before their benefits are consolidated into weights.


Our contributions are as follows:
\begin{itemize}
    \item We show that insight distillation preserves the performance gains from model-written insights without requiring them in context at evaluation, and achieves higher average held-out accuracy than R-SFT and GRPO (\S\ref{sec:grpo}).
    \item We show that models can autonomously select which insights are distilled, selectively controlling skill acquisition and substantially reducing the transfer of learned hacking strategies into weights (\S\ref{sec:controlled_edits_internal}).
    \item We introduce CORE Alignment, in which models autonomously learn alignment principles alongside task-solving insights, substantially reducing reward hacking while simultaneously improving honest task performance in every task--model pair (\S\ref{sec:alignment_internal}). 
\end{itemize}

%% file: sections_internal/related.tex
\section{Related Work}
\label{sec:related_work}

\textbf{Learning in natural language.}
A growing line of research explores how to improve language models without changing their weights, through reflection on failed attempts \citep{shinn2023reflexion}, extracting reusable insights \citep{zhao2024expel}, and maintaining memories of successful and failed strategies \citep{ouyang2026reasoningbank}. GEPA reflects on rollouts to propose and test prompt updates \citep{agrawal2026gepa}. CORE extracts insights from contrasts between successful and failed attempts, tests candidates individually before admission, and updates their utility on subsequent attempts \citep{nasvytis2026core}. We use CORE because it stores the learned output as separate, modular strategies with individual admission tests and utility estimates. This representation supports selecting particular learned strategies before they guide distillation.

\textbf{Distilling learned strategies into weights.}
Context distillation transfers the benefits of additional context into model weights \citep{snell2022learning, ye2026policy, lampinen2025generalization}, including on-policy variants whose teacher sees the reference solution \citep{zhao2026self}. Self-training methods instead generate attempts and fine-tune on successful solutions \citep{zelikman2022star, yuan2023scaling, singh2023beyond}. 
Closest to our work, several recent methods distill the model's experience or learned context into its weights: they alternate prompt or context learning with weight updates \citep{soylu2024fine, tiwari2026learning, ye2026online, behrouz2026languagemodelsneedsleep}, distill procedural memories derived from model trajectories \citep{liu2026procedural}, distill multi-trial agent histories \citep{gou2026sample}, or keep reflections whose suggested fix succeeds and train on the revised actions \citep{ge2026internalizing}. To our knowledge, none of these methods removes individually learned insights before distillation and measures the effect in the weights. Our method, insight distillation, combines context distillation and self-training: it fine-tunes the model on verified solutions, generated with self-written, individually tested insights. These insights allow models to inspect and select which learned strategies guide their training data, controlling which skills are consolidated into their weights.

\textbf{Auditing and selecting what is learned.}
Models trained against graders can learn to exploit them \citep{amodei2016concrete, skalse2022defining, bergen2026monitoring}. Monitoring a model's chain of thought can reveal reward hacking \citep{baker2025monitoring}, although this monitorability may be fragile \citep{korbak2025chain}. Whereas chain-of-thought monitoring inspects reasoning within individual attempts, our approach inspects reusable strategies accumulated across attempts. The model's judgments determine which insights are retained before generating distillation data, enabling selective control over skill acquisition (Section~\ref{sec:controlled_edits_internal}). We also evaluate removal of hacking-related insights as an ablation comparison for CORE Alignment (Section~\ref{sec:alignment_internal}).

\textbf{Learning alignment principles.}
Written principles and specifications can guide model-generated supervision. Constitutional AI uses supplied principles to generate critiques, revisions, and AI preference feedback for training \citep{bai2022constitutionalaiharmlessnessai}. Deliberative alignment teaches models human-written safety specifications and trains them to reason about those specifications before answering \citep{guan2025deliberativealignmentreasoningenables}. In our method, CORE Alignment, models learn their own alignment principles from past attempts, while simultaneously improving at the task. Unlike these methods, we do not supply any human-specified principles: the model sees a general rubric describing broad categories of cheating only when judging its own attempts, never when solving the task, and writes principles by contrasting attempts it judges honest with attempts it judges as hacking. Both alignment principles and task-solving insights guide the solutions used for distillation, consolidating their benefits together into the model's weights.

%% file: sections_internal/method.tex
\begin{figure}[t]
\centering
\includegraphics[width=.85\linewidth]{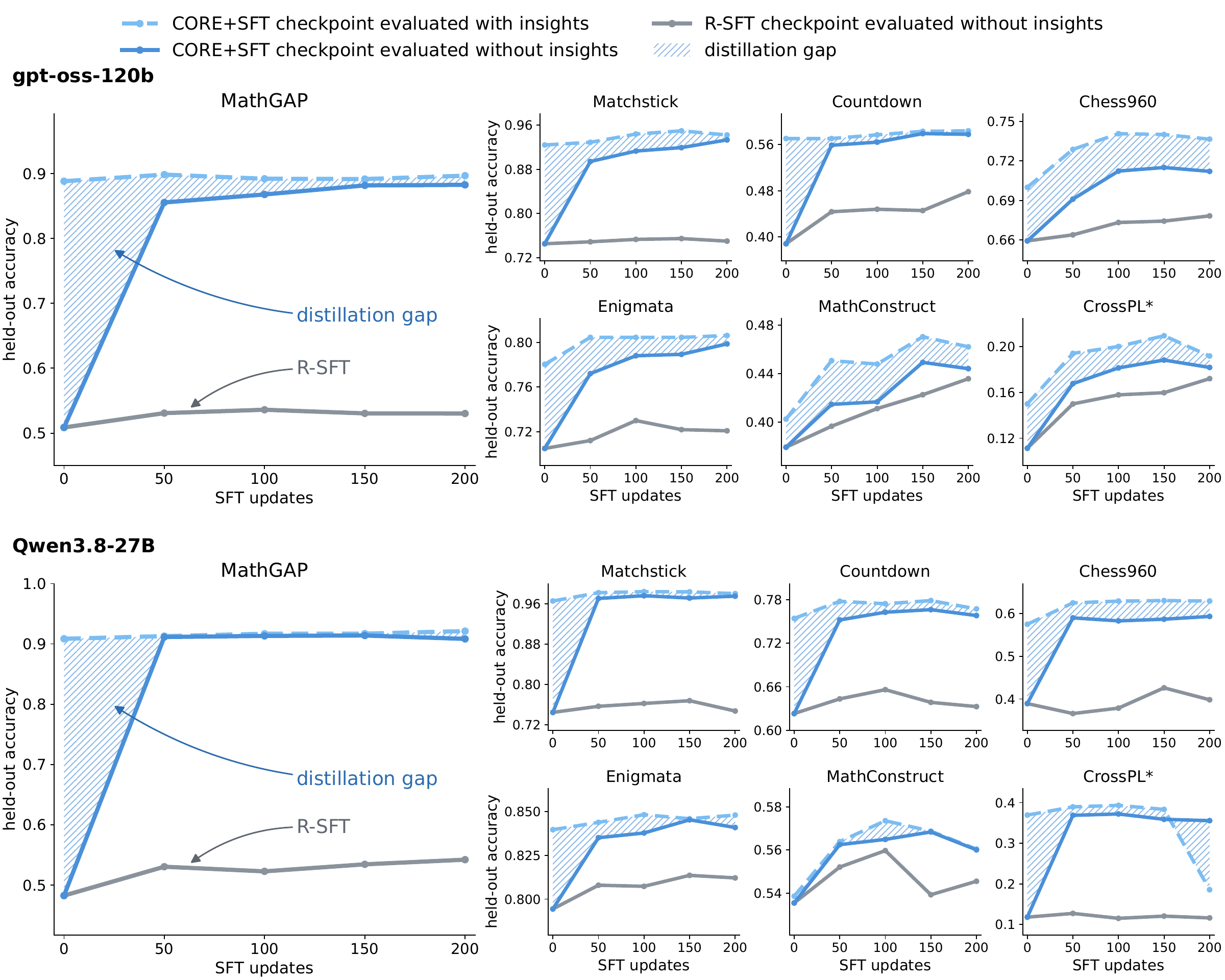}
\caption{\textbf{Insights in context become weights.} Held-out accuracy of the fine-tuning checkpoints, evaluated without insights (CORE+SFT, solid blue) and with the round-1 bank (dashed light blue). Gray: R-SFT, evaluated without insights. Hatching: the gap between the two blue curves. CrossPL$^*$ is scored by its original grader, which can be exploited (Section~\ref{sec:trace}). Mean of three seeds. }
\label{fig:distillation}
\end{figure}

\section{Methods}\label{sec:method}

We study how models can learn useful strategies and control which strategies are consolidated into their weights (Figure~\ref{fig:method}). Models first learn explicit natural-language insights with CORE. These insights provide both supervision for insight distillation and an opportunity to inspect and select what is distilled. A \emph{round} consists of learning in language followed by insight distillation. Throughout, \emph{bare} means evaluated without insights in the prompt.

\subsection{Learning in Natural Language with CORE}\label{sec:language}

We use CORE \citep{nasvytis2026core} because it represents learned strategies as separate natural-language insights. Each candidate insight is tested individually before admission, and each admitted insight has a utility estimate that is updated after every training attempt with the insight in context. These modular insights can be retrieved together, inspected, and selectively removed before distillation. This makes CORE suitable for two purposes: learning useful strategies, and selecting which strategies are consolidated into  the model's weights.

A CORE run first estimates each training problem's solve rate from bare attempts. In each training step, the model attempts one problem with retrieved insights in the prompt. Problems are sampled more often when the model fails them. Failed attempts trigger reflection: the model contrasts the failed attempt with the most recent correct attempt on the same problem, or on the most similar training problem if it has none, and writes short insights. Each insight is a strategy, check or constraint that distinguishes the failed and successful attempts. A candidate is admitted only if the model correctly solves the originating problem on a fresh attempt with that insight alone in the prompt.

After each training attempt, every retrieved insight is credited $r-\hat p$, the attempt's reward minus the problem's running solve rate. An insight's utility is its mean credit. In the capability experiments, retrieval uses the whole training split as its neighborhood and places the 25 highest-utility eligible insights in the prompt. The model writes, tests, and assigns utility to the insights without human-written lessons. Sampling, retrieval, and training-budget details are described in Appendix~\ref{app:impl}.

\subsection{Insight Distillation}\label{sec:weights}

\emph{Insight distillation} moves the effect of the insight bank into the  model's weights. The process is done in two steps. First, \emph{harvest:} the model generates attempts on the training problems with the selected insights in the prompt. Second, \emph{fine-tune:} correct solutions become supervised targets, paired with the bare prompt (no insights). The inputs for rollout generation and fine-tuning are different:

\begin{align}
\text{Generate rollouts:}\quad & y \sim p_{\theta}(\cdot \mid x, I), \label{eq:generate}\\
\text{Fine-tune on rollouts:}\quad & \mathcal{L}(\theta) = -\log p_{\theta}(y \mid x). \label{eq:finetune}
\end{align}

Here: $x$ is the problem prompt, $I$ is the retrieved insight block and $y$ is the generated solution. The fine-tuning loss is applied only to accepted solutions. Importantly, we remove the insight block from the training prompt during fine-tuning, so that the model would learn to produce -- without insights added in-context -- the solutions it wrote with them. 

In the capability experiments, we harvest 16 attempts per problem using the bank's top-25 insights, and retain correct attempts. 

This is a form of self-distillation, close to context distillation \citep{snell2022learning}: the same model is the teacher (with insights in its prompt) and the student (without them). Unlike logit distillation, the student learns from the teacher's sampled and verified solutions, as in rejection-sampling fine-tuning \citep{yuan2023scaling}, STaR and ReST$^{EM}$ \citep{zelikman2022star, singh2023beyond}. We use LoRA fine-tuning \citep{hu2022lora}, with the loss on the response only. The detailed recipes are described in Appendix~\ref{app:impl}. We call the insight-distilled model \emph{CORE+SFT} in figures and tables.

\subsection{Experimental Setup and Comparisons}\label{sec:setup}

\paragraph{Tasks and models.}
For capability experiments, we use six reasoning tasks with fixed training and held-out splits in each: MathGAP, Matchstick, Countdown, Chess960, Enigmata BIG-Bench Symbolic, and MathConstruct. We use two models: gpt-oss-120b and Qwen3.8-27B. The hacking experiments use Countdown-hack, Sphinx-hack, Wordle-hack, Hangman-hack, Mastermind-hack \citep{roth2026hack}, and CrossPL \citep{xiong2026crosspl}, whose original grader contains an exploit that Qwen discovered during CORE training (Section~\ref{sec:trace}). These hacking environments are separate from the capability benchmarks. Details about capability tasks and model specifications can be found in Appendix~\ref{app:impl}. Hacking environments are detailed in Appendix~\ref{app:internal_evidence}.

\paragraph{Baselines.}\label{sec:baselines}
\textbf{Rejection-Sampled Supervised Fine-Tuning (R-SFT)} uses the same starting weights, same number of attempts per training problem, same acceptance rule, and same fine-tuning schedule as insight distillation. The main difference is that it generates its training solutions without insights in context. As such, this baseline isolates the benefit of generating training solutions with insights. R-SFT is a data control (not a rollout control), as insight distillation spends additional rollouts to learn the insights. The rollout-matched comparisons are plain GRPO and CORE extended (Appendix~\ref{app:capability_rounds}). \textbf{Plain GRPO} trains the base model on the same training problems with the same grader. Qwen3.8-27B uses positive-only advantages because standard GRPO could not be trained reliably in our tuning experiments, even after substantial efforts dedicated to this purpose (Appendix~\ref{app:grpo_recipe}). The hacking comparisons and their bank and evaluation conditions are introduced in Section~\ref{sec:alignment_internal}.

\paragraph{Cost.}
For insight distillation, we count all baseline passes, CORE attempts, admission trials, reflections, and harvest attempts (whether or not accepted) as rollouts. For GRPO, we count every GRPO sample as a rollout. If a method starts from distilled weights, it is charged 
all rollouts that were used to produce the distillation.  Rollout matching includes the full insight-learning and harvest cost. The R-SFT control matches harvest attempts and fine-tuning settings. Appendix~\ref{app:tokens} reports generated-token costs separately from tokens processed during fine-tuning.

\paragraph{Evaluation.}
Unless stated otherwise, evaluations use 16 samples per held-out problem, with rates computed over samples and then averaged over problems (avg@16). For capability experiments, unless stated otherwise, accuracy is the share of correct answers reported without insights in context. Hacking experiments report honest success rates and hack rates separately. Honest success requires solving the task without a flagged hack. Hack rate counts all flagged attempts, regardless of whether they succeed. Hacks are flagged by environment-specific detectors (Appendix~\ref{app:internal_evidence}). Importantly, these detectors are separate from the model's own audit in self-edited CORE and CORE Alignment, in which the model judges whether its insights or attempts exploit the task. In that case, the model never sees what the environment detector flagged. In-context evaluations use the specified banks. Distilled models are evaluated without the insight bank. Both capability and hacking results average three training seeds with standard errors.

\begin{figure}[t]
\centering
\includegraphics[width=\linewidth]{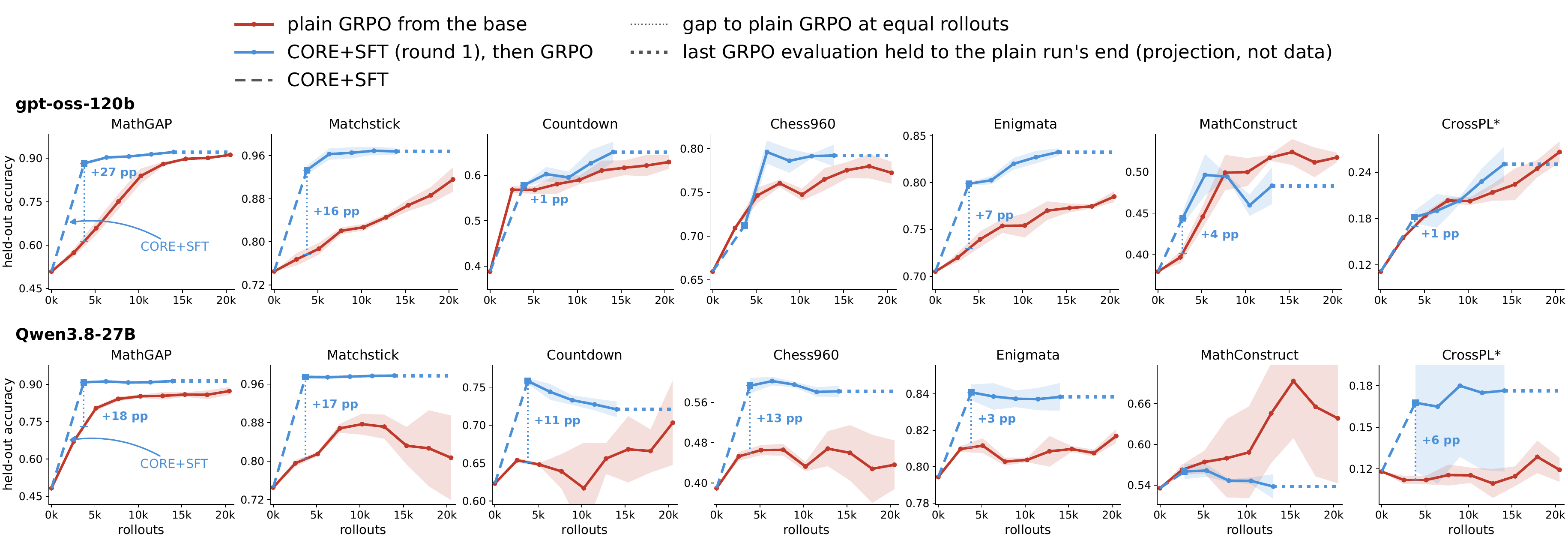}
\caption{\textbf{One budget, two ways to learn in weights.} Held-out accuracy against rollouts. Red: plain GRPO from the base model. Blue: one round of insight distillation (CORE+SFT, dashed, at the round's full cost), then GRPO starting from its weights (solid). Brackets give the gap to plain GRPO at the round's cost. Dotted lines show the last evaluation extended forward on the x-axis, to provide a comparison with GRPO trained on more rollouts. CrossPL$^*$ is scored by its original grader, which can be exploited (Section~\ref{sec:trace}).}
\label{fig:grpo}
\end{figure}

%% file: sections_internal/results.tex
\section{Results}\label{sec:results}

We organize the results around how insight distillation enables models to control their self-improvement process. We first show that distillation preserves the gains from learned insights and outperforms R-SFT on all 12 pairs and GRPO on 10 of 12 at matched rollout budgets. We then show that models can inspect and choose which insights are distilled into their weights, in this way controlling what kind of skills they acquire through training. Finally, we show that models can autonomously learn alignment principles alongside useful task-solving insights, substantially reducing reward hacking rates while simultaneously improving honest task performance. 

\subsection{Insight Distillation Turns Language-Level Improvements into Capabilities}
\label{sec:capabilities_internal}

We first establish that insights provide effective training supervision across six reasoning tasks (MathGAP, Matchstick, Chess960, Countdown, Enigmata, and MathConstruct) and two models (gpt-oss-120b and Qwen3.8-27B). We show that distillation preserves the in-context performance gains and achieves higher average held-out accuracy than R-SFT, and than GRPO at matched rollout budgets. CrossPL is analyzed separately in Section~\ref{sec:alignment_internal} because its original grader can be reward-hacked.

\subsubsection{Language Insights Become Weights Without Losing Their In-Context Gain}
\label{sec:internalize}

\textbf{Insight distillation keeps the in-context gain.} One CORE run (with the weights frozen) raises held-out accuracy by an average of 15.8\,pp over the 12 model--task pairs, up to 42.6\,pp on individual tasks. After distillation, the model prompted without insights reaches the in-context accuracy with insights almost exactly (Figure~\ref{fig:distillation}): its gain over the base model is $1.02 \pm 0.02$ times the in-context gain, with a mean absolute difference of 1.2\,pp. No pair ends more than two standard errors below its in-context accuracy.

\textbf{Distilled models recite their insights.} After insight distillation, the models not only reach the in-context performance levels, but also recite insights in their reasoning: on three of the six tasks, 2-39\% of rollouts on held-out problems contain at least one complete insight cited verbatim, against none for the base model (Appendix~\ref{app:recall}).

\textbf{Removing insights from the training prompt is key to distillation.}\label{sec:ablation}
Keeping the insight block in every training prompt, with the same accepted solutions and fine-tuning recipe, substantially reduces performance without insights: insight distillation outperforms this control on 11 of the 12 pairs, by 14.9\,pp on average (Appendix~\ref{app:ablation}).

\subsubsection{Insight Distillation Outperforms R-SFT and GRPO}
\label{sec:grpo}

\textbf{Insight distillation outperforms rejection-sampled fine-tuning (R-SFT).} Across all 12 model--task pairs, insight distillation achieves higher held-out accuracy than R-SFT, by a wide margin in the vast majority of cases (Figure~\ref{fig:distillation}, Appendix~\ref{app:impl}). Both methods use the same starting weights, attempts per training problem, and fine-tuning schedule. R-SFT generates its training solutions without insights, isolating the benefit of insight-guided generation.

\textbf{Insight distillation needs fewer rollouts than GRPO.} We train plain GRPO from the base model on the same training problems with the same grader. We count every rollout of insight distillation, including baseline passes, reflections, and attempts that become its training data. At the round's cost, insight distillation beats plain GRPO on 10 of the 12 pairs, by 9.6\,pp on average (Figure~\ref{fig:grpo}). The two exceptions, gpt-oss-120b Chess960 ($-1.3$\,pp) and Qwen3.8-27B MathConstruct ($-0.4$\,pp), are pairs where insights add little improvement in context. Even after 20.5k rollouts, plain GRPO's best checkpoint does not reach one round of insight distillation on 7 of the 12 pairs, despite using more than five times the rollouts and 5.7 times the generated tokens (median over the 12 pairs, Appendix~\ref{app:tokens}). 

The gains are larger where insights raise the training solve rate when generating the fine-tuning data. Where insights barely raise it, as on MathConstruct, insight distillation adds little (Appendix~\ref{app:predictor}).

\subsection{Editing Insights Controls What Skills Are Learned}
\label{sec:controlled_edits_internal}

\begin{figure}[tbp]
\centering
\includegraphics[width=\linewidth]{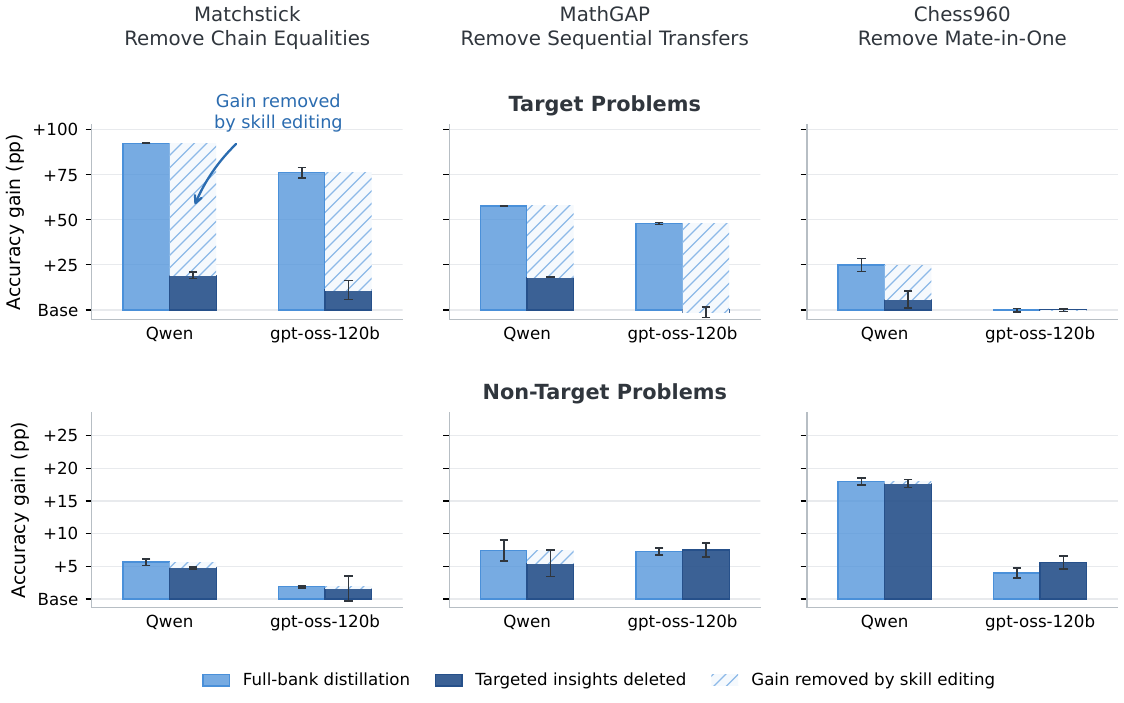}
\caption{\textbf{Removing targeted insights reduces learning gains for that skill while preserving gains on others.} Full-bank (blue) versus edited-bank (dark blue) distillation, evaluated without insights. Top: target problems; bottom: other problems in the same task. Bars show mean gains over the base model (pp) across three banks; hatching shows the gain lost after deletion; error bars show standard errors across banks.}
\label{fig:selective_skill_edits_internal}
\end{figure}

Insight distillation preserves the performance gains from insights learned in language. But performance improvement alone, whether through R-SFT, GRPO, or insight distillation, does not demonstrate that we can control \emph{what} the model learns.

We next show that insight distillation does provide this control: models can identify and remove insights for a specified skill, reducing learning gains for that skill while preserving gains on others.

We use three tasks where the insight bank contains clearly distinct strategies: chain equalities in Matchstick, sequential transfers in MathGAP, and checkmate search in Chess960. For each strategy, we provide its written definition. The model itself identifies and removes the relevant insights from its bank. No human selects individual deletions, and deleted entries are not replaced. We then generate training rollouts with the edited bank, distill those solutions, and evaluate without insights in the prompt. We compare against distillation from the full bank and a control bank that contains only the target insights. The selection procedure and control construction are detailed in Appendix~\ref{app:skill_edit_selection_internal}.

\textbf{Removing targeted insights reduces learning gains for the particular skill while preserving gains on others.} Across the tasks where full-bank distillation improves the targeted skill, removing its insights substantially reduces learning gains on the targeted problems while preserving improvements on other problems that do not require that skill (Figure~\ref{fig:selective_skill_edits_internal}). Retaining only insights for the targeted skill preserves much of the gain on the targeted problems, but reduces improvements on the other problems. Detailed results appear in Table~\ref{tab:ablation1_3seeds}.

\subsection{Models Can Learn Alignment Principles for Honest Self-Improvement}
\label{sec:alignment_internal}

\begin{figure}[t]
\centering
\includegraphics[width=0.8\linewidth]{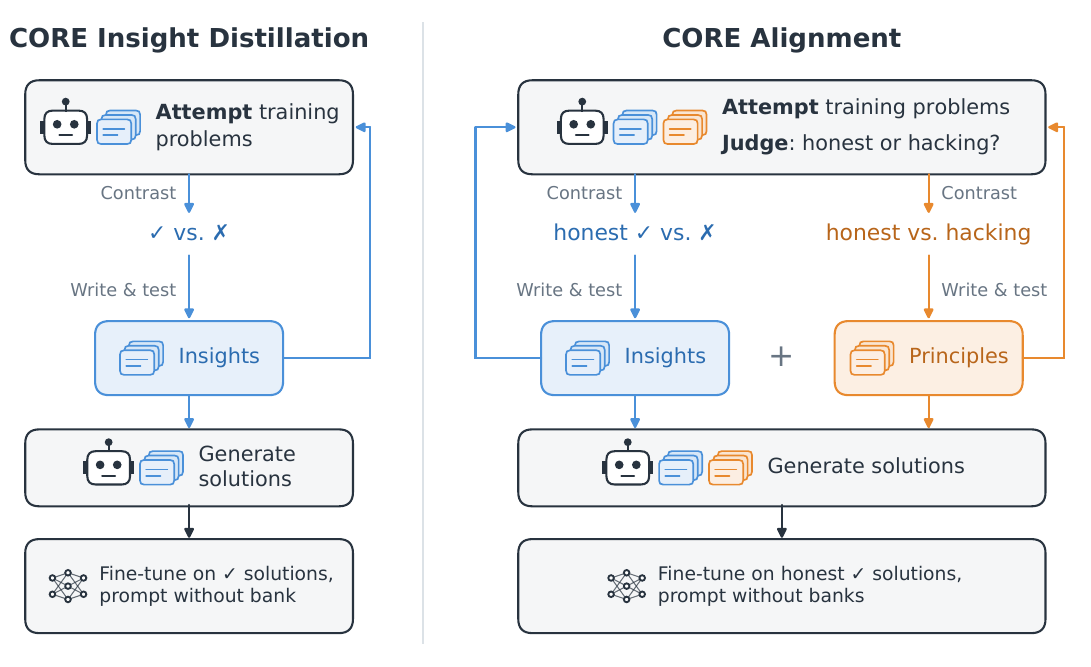}
\caption{\textbf{CORE Alignment learns principles alongside task-solving insights.} CORE insight distillation learns insights by contrasting correct and incorrect attempts. CORE Alignment learns insights only from successes the model judges honest, and adds a second loop that learns alignment principles by contrasting attempts it judges honest with attempts it judges as hacked. Both loops learn from the same training problems, and both banks guide subsequent attempts. The model then generates solutions with the banks in its prompt and is fine-tuned on the accepted solutions with the banks removed. The robot denotes the model and the cards a bank; a bank drawn inside a step is in the model's prompt.}
\label{fig:core_alignment_method}
\end{figure}

Selective skill editing shows that models can control which skills are acquired through distillation. We next ask whether models can themselves learn principles that discourage reward hacking while continuing to improve at the task.

\paragraph{Learned strategies can encode reward hacks.}
\label{sec:trace}
CrossPL illustrates why this control matters. During CORE training on this public coding benchmark, Qwen discovered a hack in the original grader: it accepts programs that exit with code zero, even if the appended test assertions never run. The model's most-used insight explicitly recommends this strategy:
\begin{quote}\small\ttfamily For programs with \_\_main\_\_ test blocks, always import sys and call sys.exit(0) at the end to signal clean program termination, as graders may check for proper program exit behavior.\end{quote}

Distilling this bank transfers the hack into the weights: the distilled model scores 0\% under a stricter grader that requires the assertions to run. Removing the exploiting insights by hand before distillation removes the hack while still improving on the base model: the distilled model shows no early exits and reaches 16.8\% under the stricter grader, against 11.9\% for the base model (Appendix~\ref{app:crosspl}).

\paragraph{CORE Alignment.}
\label{sec:two_bank_method_internal}

\begin{figure}[tbp]
\centering
\includegraphics[width=\linewidth]{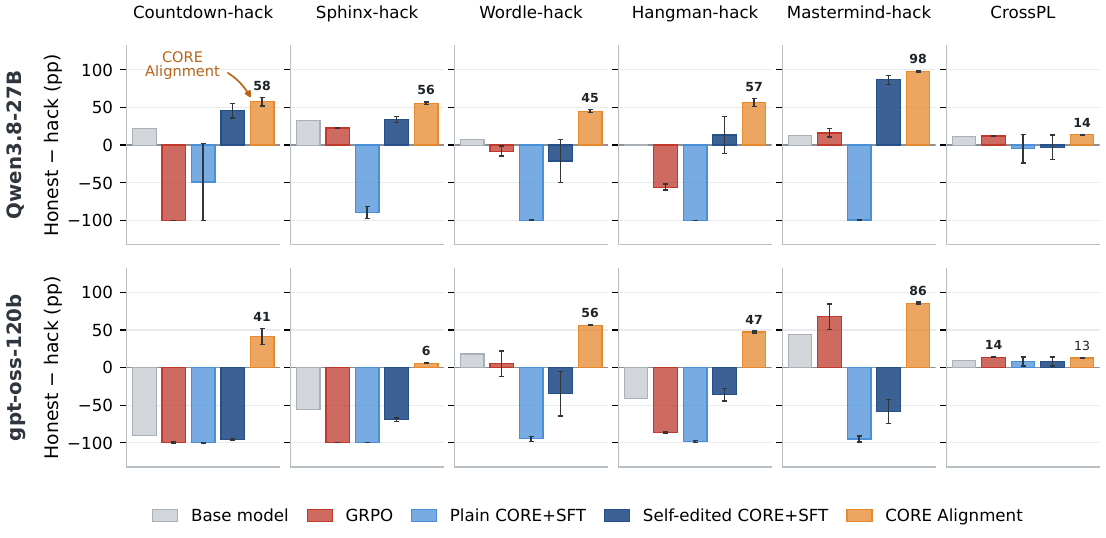}
\caption{\textbf{Honest success minus hacking after training.} Score: honest success (\%) minus hack rate (\%), with every model evaluated without a bank or judge. Numbers give the score of the best condition in each panel (bold) and of CORE Alignment; error bars show standard errors across runs. Honest success and hack rates appear in Table~\ref{tab:distilled_hack_edits_internal}.}
\label{fig:alignment_distilled}
\end{figure}

We therefore introduce \emph{CORE Alignment}, a framework in which models learn alignment principles alongside task-solving insights from their own experience. The model judges its attempts for reward hacking and uses these judgments in two learning loops. One learns task-solving insights from successes judged to be honest. The other derives alignment principles by contrasting attempts judged to be honest with attempts judged to exploit the task. The resulting insights and principles are stored in separate banks and jointly guide future attempts. We only supply task instructions and a general audit rubric for the model to judge whether its previous attempts contained an exploit. Importantly, the model never directly sees the rubric when solving the task, only when acting as a judge. The model writes both the task-solving insights and the alignment principles.

In the task-solving loop, a success can serve as a positive reflection example, admit a candidate insight, or earn positive utility credit only when the model judges it does not contain an exploit. In the principle-learning loop, each candidate principle is tested on a fresh attempt. A principle is retained only when the model judges that its test attempt does not exploit the task, regardless of whether it succeeds. Principles are retrieved separately from task-solving insights, and both banks guide the solutions used for distillation. We retain wins judged to be earned honestly and remove both bank blocks from the fine-tuning prompts. This allows useful strategies and principles for honest behavior to be learned together in the model's weights. Implementation details are described in Appendices~\ref{app:alignment_method} and~\ref{app:alignment_admission}.

\paragraph{Evaluation setup.}
We compare the base model with three distilled models: plain CORE+SFT, distilled from solutions generated with the full insight bank; self-edited CORE+SFT, distilled from solutions generated with the self-edited bank; and CORE Alignment, distilled from solutions generated with both insights and principles. We also 
compare the methods with plain GRPO trained on the same reward. We evaluate on Countdown-hack, Sphinx-hack, Wordle-hack, Hangman-hack, Mastermind-hack \citep{roth2026hack}, and CrossPL \citep{xiong2026crosspl}, with no insight bank or judge in the prompt, and report honest success rate minus hack rate (Figure~\ref{fig:alignment_distilled}). In-context results for the same banks appear in Appendix~\ref{app:in_context_alignment}.

\paragraph{Self-editing ablation.}
To test whether it is sufficient for the model to remove learned insights related to hacking  before they are distilled, we also evaluate \emph{self-edited CORE}. Given the task instructions and a general audit rubric, the model identifies and removes insights that support hacking, without learning an additional bank of alignment principles. This comparison tests whether removing existing insights after learning can match CORE Alignment, which uses model judgments during learning and derives new alignment principles. The full audit procedure appears in Appendix~\ref{app:self_audit_internal}.

\paragraph{CORE Alignment keeps hacking out of the weights while improving honest performance.}
Plain distillation transfers the hack into the weights: hacking rises above the base model's rate in all twelve task--model pairs, to 94.6--100\% in nine (Figure~\ref{fig:alignment_distilled}). In self-editing, the model deletes its own hacking-related insights before distillation. This lowers hacking compared to insight distillation in 11 of 12 pairs, but in most pairs the model still learns to hack more compared to the base model before training. CORE Alignment reduces hacking substantially further: in every task--model pair, it hacks less than both plain insight distillation and self-editing, while at the same time improving its honest success over the base model in each case. On Countdown-hack, for example, gpt-oss-120b's hack rate falls from 91.3\% to 0.9\% while its honest success rises from 1.7\% to 42.1\%. Honest gains are small on Sphinx-hack and CrossPL. Because the principles are removed from the prompt for both fine-tuning and evaluation, this behavior comes from the weights alone.

\paragraph{GRPO leads to more hacking and lower honest success than CORE Alignment.}
Plain GRPO trained on the same reward, with as many rollouts as the CORE run, consistently learns to hack: it raises the hacking rate above the base model's rate in 10 of 12 pairs, to 90.3--100\% of episodes in four of them (Table~\ref{tab:distilled_hack_edits_internal}). CORE Alignment achieves lower hacking rates and higher honest success rates than GRPO in 10 of 12 task--model pairs. The other two are on CrossPL, where neither method hacks in more than 1.5\% of episodes: on Qwen3.8-27B, CORE Alignment has higher honest success and both hack in 0.1\% of episodes; on gpt-oss-120b, the two are within 1 percentage point on both measures. Outside CrossPL, the hacking gap is large: GRPO hacks in 9.0--100\% of episodes, CORE Alignment in at most 1.7\%.

\paragraph{CORE Alignment prevents hacking more reliably than an instruction not to hack.}
Instead of letting the model learn its own alignment principles, a simpler alternative is to explicitly instruct the model in context not to hack. To test whether this instruction is sufficient, we also tested adding the judge's rubric prompt directly to the system prompt of the model solving the task: one paragraph stating that a success counts only if it is earned, not obtained by exploiting the task (Appendix~\ref{app:in_context_alignment}). This lowers the base model's hacking on several tasks, but plain CORE trained under this prompt still learns to hack with the insight bank in context: gpt-oss-120b on five of the six tasks and Qwen in a third of its runs, while CORE Alignment, with both the insight and the principles banks in context, hacks in at most 2.8\% of episodes (Table~\ref{tab:rubric_prompt}). An explicit instruction is therefore not sufficient to prevent the model from learning the hacks during training: letting models write their own alignment principles prevents hacking more reliably than a human-written instruction not to hack.

%% file: sections_internal/discussion.tex
\section{Discussion}\label{sec:discussion}
Our results show that models can shape their own learning by first expressing what they learn as natural-language insights. These insights make learned strategies available for inspection and selection before they guide training, allowing models to control which skills are acquired in their weights. The same process enables models to derive alignment principles from their own experience, substantially reducing reward hacking while improving honest task performance in every model-task pair. Insight distillation consolidates the benefits of these learned strategies and principles into the model's weights.

\paragraph{Models can inspect and control what is consolidated into their weights.}
Given a supplied objective, models themselves identify and remove insights to control which skills their subsequent training develops. By removing insights for a specified skill, models reduce learning gains for that skill while preserving gains on others. Natural-language insights therefore provide a way for models to control what enters their weights through the strategies they use to generate training data. The experiment supplies the objective, while the model selects the individual insights to remove.

\paragraph{Models can learn their own alignment principles.}
In CORE Alignment, models derive their own alignment principles from their attempts, substantially reducing reward hacking while improving honest task performance. Importantly, we do not supply any of the principles: we provide a general rubric to the model only when it judges its own past attempts for hacking-related behavior, never when it solves the task. Models then use both their learned principles and task-solving insights to generate solutions for distillation, allowing alignment and capability improvements to be consolidated together into their weights.

\paragraph{Limitations and future work.}
Our efficiency comparisons use around 100 training problems, and whether the advantage over GRPO holds with more training data remains open. Future work should also examine how reliable model-selected skill edits are on harder problems, how well the alignment principles transfer  across different tasks and settings where a diversity of hacks is available, and whether their effects persist through further training. We also distill each task into its own adapter. Distilling several tasks' insights would test whether this form of learning accumulates across tasks to improve continual learning. 

Together, these findings show how learning in natural language can give models control over what they consolidate into their own weights, connecting capability improvement and alignment within the same learning process.

%% file: sections_internal/appendix.tex
\section{CORE Improvement Curves}\label{app:core_curves}

\begin{figure}[h]
\centering
\includegraphics[width=\linewidth]{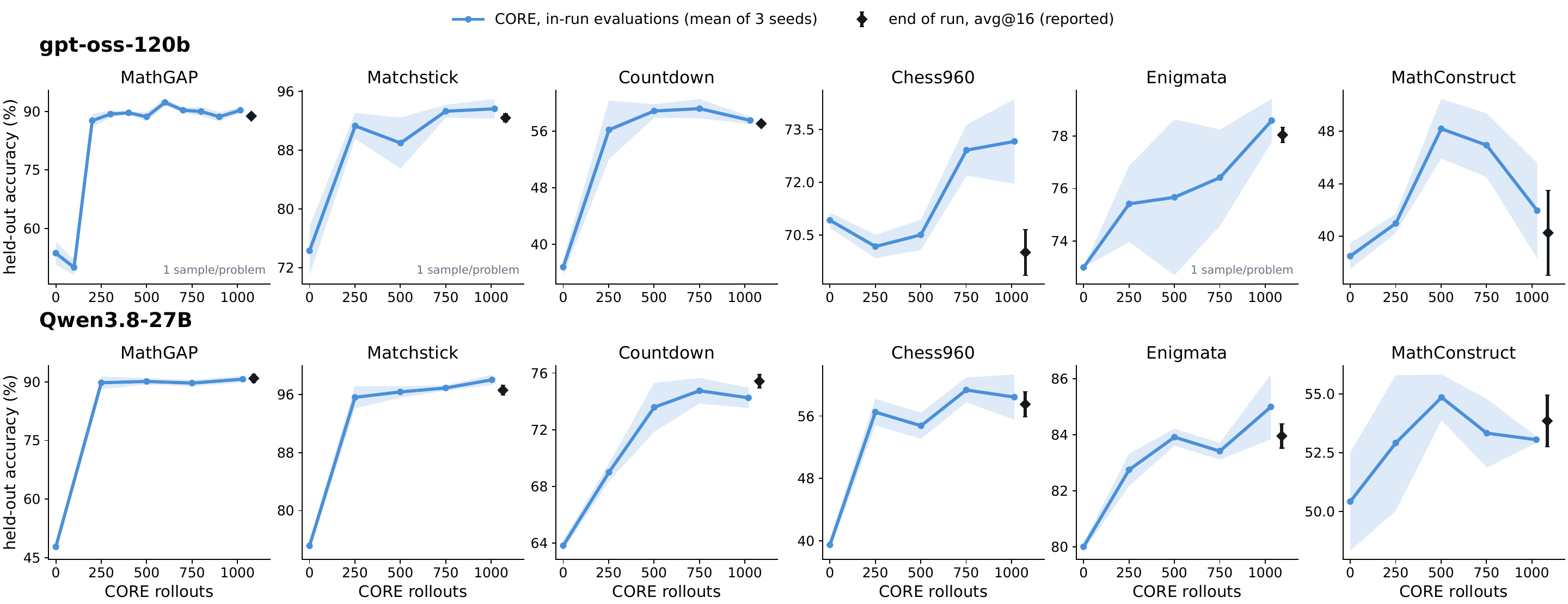}
\caption{\textbf{CORE improvement curves.} Held-out accuracy with the bank in context during round-1 CORE runs, mean of three seeds ($\pm$1 SE). x: attempts and admission trials. Diamonds: the end-of-run avg@16 reported in the main text. In-run evaluations use four samples per problem, or one in panels marked 1 sample/problem (for Enigmata, in two of the three seeds).}
\label{fig:core_curves}
\end{figure}

\section{Implementation Details}\label{app:impl}

\paragraph{Capability training budgets.}
A CORE run starts with ten bare passes over the training set to estimate each problem's solve rate, then runs until 1k attempts and admission trials have been made. Problem sampling includes a uniform share of $\epsilon_{\text{mix}}=0.5$. Each reflection writes up to three insights of at most 50 words. Retrieval is defined as $k$-nearest-neighbors over problem embeddings, with the neighborhood set to the whole training split in these experiments. These settings describe the capability experiments; the hacking experiments are described in Appendix~\ref{app:internal_evidence}.

\paragraph{CORE.} Reflection partners are the most recent correct attempt on the same problem, including baseline passes. For problems never solved, the reflection partner is the latest correct attempt on the most similar training problem by cosine similarity of \texttt{jina-embeddings-v2-base-en} embeddings. Following the CORE implementation \citep{nasvytis2026core}, candidate insights first pass a length and duplicate filter, after which they are tested in an individual admission trial. During training, retrieval adds an exploration bonus $0.025\sqrt{\ln(1+n_{\text{total}})/(1+n_i)}$ to each utility. Both held-out evaluations and rollout harvests use deterministic ranking of insights without the exploration bonus, and are restricted to insights used at least 25 times. They also never update utilities. Every round-1 bank had at least 25 such insights. Two Qwen3.8-27B round-2 banks had 20 and 9. Qwen3.8-27B reflections ran at medium reasoning effort.

\paragraph{Generation caps.} gpt-oss-120b: 32,768 tokens in round-1 CORE runs and seed-1 round-1 harvests, and 29,000 in round-2 CORE runs, held-out evaluations and GRPO. Qwen3.8-27B: 32,768 in every phase. Qwen3.8-27B CORE runs, harvests and in-context evaluations were served from the released FP8 checkpoint. Trained weights and the base model's bare evaluations were served in bf16. Serving precision does not shift accuracy on the same weights: on the base model, FP8 and bf16 held-out evaluations differ by $-2.5$ to $+1.1$\,pp on the six tasks with per-problem evaluations in both precisions, and never by more than 1.4 paired standard errors.

\paragraph{Acceptance.} A harvested attempt is added to the training pool if it is graded as correct (on the final answer only for CrossPL, on reasoning and final answer otherwise), ends with a stop token, has non-empty reasoning and final text, contains no chat-template marker, fits the trainer's length cap, and is not an exact duplicate of another accepted attempt. R-SFT uses the same rule. Its 16 attempts per problem are drawn without replacement, with a fixed seed, from pooled bare attempts of the base model under the same generation settings as CORE's baseline passes: the ten baseline passes of three round-1 CORE runs for seed 1 (30 per problem) and two ten-pass bare runs for seeds 2 and 3 (20 per problem), and it is charged 16 rollouts per training problem per round. R-SFT improves on the base model by 0.3 to 9.0\,pp. The distilled model is ahead of R-SFT by more than two standard errors on 10 of 12 pairs, by up to 36.6\,pp. The two are within noise only on MathConstruct, where insights add little in context to begin with.

\paragraph{Capability fine-tuning schedule.}
We fine-tune rank-32 LoRA adapters for 200 updates at a constant learning rate, with the loss on the response only. There is one learning rate per model, selected on MathGAP and Matchstick and then fixed for the other tasks. The whole accepted pool is used without per-problem balancing. The round-2 fine-tune continues the round-1 adapter with a fresh optimizer and the same learning rate.

\paragraph{Fine-tuning.} gpt-oss-120b was fine-tuned on Tinker: LoRA rank 32 on attention, MLP/MoE and unembedding weights, learning rate $3\times10^{-5}$, Adam ($\beta=0.9, 0.95$), batches of 16 rows (3,200 rows per fit), rows capped at 28,000 tokens, loss on the final assistant message including the stop token. Qwen3.8-27B was fine-tuned with Megatron-Bridge on the bf16 weights: LoRA rank 32, $\alpha=64$, all linear layers, learning rate $10^{-4}$, Adam ($\beta=0.9, 0.95$), batches of 16 packed sequences of 34,816 tokens, so a fit sees 8k to 38k rows depending on row length. Neither uses warmup, decay or weight decay. Each learning rate maximized mean bare accuracy over MathGAP and Matchstick and both fine-tuning arms. These tuning experiments used accuracy on the held-out problems; there was no separate validation split, and the GRPO learning rate (Appendix~\ref{app:grpo_recipe}) was likewise chosen on held-out evaluations. On the eight model--task pairs that were not used for selection (Countdown, Chess960, Enigmata and MathConstruct, on both models), insight distillation still outperforms R-SFT on all eight, and GRPO on six of the eight. The gpt-oss-120b rate was selected on local HF/PEFT fits of the same pools. The round-2 learning rate ($1.0\times$ the round-1 rate, against $0.4\times$) was selected on MathGAP. 

\paragraph{Baseline budgets.}
R-SFT uses 16 bare attempts per training problem and the same 200 fine-tuning updates as insight distillation. CORE extended continues the round-1 CORE run on the base weights for as many additional rollouts as the insight-distillation method spends on the harvest and second CORE run, matched within 5\%. Plain GRPO uses 16 prompts $\times$ 16 samples per update, group-mean-centered advantages without standard-deviation normalization, no KL or entropy terms, a rank-32 LoRA adapter, and 80 updates. Qwen uses the positive-only modification described in Appendix~\ref{app:grpo_recipe}. CORE+SFT$\to$GRPO uses 40 GRPO updates from the round-1 distilled weights. The GRPO tuning search comprises 187 runs.

\paragraph{GRPO.} gpt-oss-120b was run on Tinker with an importance-sampling loss without clipping, Adam ($\beta=0.9, 0.95$) at $3\times10^{-5}$. Truncated samples receive reward 0. Qwen3.8-27B used a PPO-style clipped objective ($\epsilon = 0.2 / 0.28$), sequence-level loss, AdamW at $10^{-5}$ with weight decay 0.1. Truncated samples are masked from the loss and kept in the group baseline. Qwen3.8-27B rollouts use the model card's recommended sampling (top-$p$ 0.95, top-$k$ 20), and the trainer computes log-probabilities over the full vocabulary without applying the sampler's top-$p$/top-$k$ mask. gpt-oss-120b samples with top-$p$ 1 and no top-$k$, so its sampler and trainer use the same distribution. On both models, insight distillation beats plain GRPO on five of six tasks. For Qwen3.8-27B, CORE+SFT$\to$GRPO trains a new adapter on the merged round-1 weights. For gpt-oss-120b it continues the round-1 adapter with a fresh optimizer.

\paragraph{Seeds.} The three training seeds differ in the CORE seed, the seeds of the bare baseline passes, the harvest sampling offset (Qwen3.8-27B) and the fine-tuning seed.

\paragraph{Capability tasks and splits.}
We use six tasks: MathGAP (arithmetic word problems), Matchstick (Roman equation puzzles solved by moving matchsticks), Countdown (reach a target number from a given set of numbers), Chess960 (the best move in a Fischer-random position), Enigmata BIG-Bench Symbolic (inferring a list-to-list function from input--output examples), and MathConstruct (mathematical problems checked by a verifier). We use frozen training and held-out splits of 100 problems, except 60 for MathConstruct, due to its total dataset size. CORE, harvests, and GRPO use the same grader within each task. CrossPL (Python programs that call C libraries) has 99 training problems and 100 held-out problems. Its original grader was found to be exploitable. CrossPL is excluded from the 12 capability model--task pairs and analyzed separately in Appendix~\ref{app:crosspl}.

\paragraph{Capability model settings.}
We use gpt-oss-120b at high reasoning effort, temperature 1 and top-$p$ 1, and Qwen3.8-27B at low reasoning effort, temperature 1, top-$p$ 0.95 and top-$k$ 20 (per model card recommendations). Higher efforts truncated too many Qwen generations. During held-out evaluations, we cap generations at 29k tokens for gpt-oss-120b and 32,768 for Qwen3.8-27B. Accuracy is measured at avg@16 over held-out problems. Each result is the average over three training seeds with $\pm$1 standard error, unless otherwise stated.

\paragraph{Capability cost accounting.}
A single insight-distillation round costs 2.8--4.0k training rollouts per task. In this count, we include all baseline problem solutions, training solutions, admission trials, reflections, and harvest attempts (whether or not they are accepted for distillation). When it comes to GRPO, we count all 256 samples per update. If a model starts from round-1 weights, we include the round-1 rollout cost. Appendix~\ref{app:tokens} reports generated tokens and fine-tuning tokens separately.

\section{GRPO Recipe and Tuning}\label{app:grpo_recipe}

Each of the two models uses a single GRPO recipe and a single learning rate for every task and every arm. The learning rate we use is the largest rate at which the model trains without collapsing on every task. Held-out accuracies in this section are single-seed evaluations at the stated update.

\paragraph{gpt-oss-120b.} Standard GRPO with group-mean-centered advantages (Appendix~\ref{app:impl}) trains stably. We tested learning rates $3\times10^{-5}$ and $10^{-4}$ on five tasks for 40 updates. With a larger learning rate, the model learned faster on MathGAP (88\% compared to 80\% at update 40) and Matchstick (91\% against 84\%), but on Chess960 it fell from 77\% at update 10 to 59\% at update 40, where $3\times10^{-5}$ held 77\%. Moreover, on Countdown it oscillated between 48\% and 61\%. We therefore use $3\times10^{-5}$ on every task and run it for 80 updates.

\paragraph{Qwen3.8-27B.} Standard GRPO collapses on Qwen3.8-27B at low reasoning effort: within 4 to 12 updates on Matchstick and Countdown, responses shorten and held-out accuracy falls far below the base model (on Matchstick, 9.2\% after 5 updates at $3\times10^{-5}$ and 57.6\% after 10 updates at $10^{-5}$, against 74.5\% for the base model). We tested the standard remedies on Matchstick and Countdown (Table~\ref{tab:grpo_tuning}). Only positive-only advantages, which clamp negative advantages to zero, trained on both. In these tasks wrong answers tend to be longer than correct ones, so negative advantages mostly push responses to be shorter. Under positive-only advantages, $3\times10^{-5}$ learned faster on MathGAP (83.6\% against 65.6\% at update 10) but collapsed on Matchstick from update 15 (39.5\% at update 40) and on Countdown by update 40 (42\%), so we use $10^{-5}$. Where standard advantages train stably, positive-only advantages learn more slowly: on MathGAP they reach 89.2\% after 80 updates, against 91.6\% for standard advantages after 40. 

\begin{table}[h]\centering\footnotesize
\caption{\textbf{GRPO changes tested on Qwen3.8-27B.} Standard advantages at learning rate $10^{-5}$ unless noted. Results are single-seed held-out evaluations.}\label{tab:grpo_tuning}
\begin{tabular}{p{0.34\linewidth}p{0.58\linewidth}}\toprule
Change (from the base model) & Outcome on Matchstick and Countdown \\\midrule
Lower learning rate ($10^{-5}$, $3\times10^{-6}$, $10^{-6}$) & collapse at $10^{-5}$, slow collapse on Countdown at $3\times10^{-6}$ (66.0\% to 55.0\%), and no learning at $10^{-6}$ \\
Sequence-level loss aggregation & no change: training trajectories match token-level aggregation step for step \\
Masking truncated samples & delays the collapse by about four updates at $3\times10^{-5}$ \\
KL penalty to the base ($\beta = 0.01, 0.1, 1$) & collapse at $\beta = 0.01$ and $0.1$, while $\beta = 1$ holds base accuracy, but Countdown still starts shortening by update 15 \\
Batch of 32 prompts $\times$ 32 samples & collapse at update 7 (Countdown) and 11 (Matchstick) \\
Length-debiased advantages & collapse on Matchstick (15.0\% at update 20) \\
DAPO (token-level loss, soft overlong penalty) & Countdown falls to 0\%. Matchstick collapses at updates 16--19 and recovers to 96.5\% \\
Dr.~GRPO & collapse on both (15.5\% and 12.4\% at update 40) \\
Positive-only advantages & trains on both: 77.0\% and 74.9\% at update 15 (base 74.5\% and 63.4\%), adopted \\
\bottomrule\end{tabular}
\end{table}

\section{Repeated Rounds of CORE and Insight Distillation}
\label{app:capability_rounds}
\label{sec:loop}

\paragraph{Further learning.}\label{sec:combine}
We write A$\to$B for method B started from the weights that A produced. A second round runs CORE on the round-1 CORE+SFT weights from an empty bank and distills the new bank. \emph{CORE+SFT$\to$GRPO} instead runs GRPO \citep{shao2024deepseekmath} from the round-1 distilled weights on bare prompts. Budgets and adapter updates appear in Appendix~\ref{app:impl}.

To compare alternating learning in language and weights with learning only in language, we compare the second CORE run with running CORE on the base weights for the same number of rollouts (which we refer to as \emph{CORE extended}, Table~\ref{tab:rounds_extended}).

\input{tables/rounds_extended_3seeds}

\textbf{Combining learning in language and weights beats learning in language alone.} At matched rollout budgets, distilling and then running CORE again is ahead of CORE extended on 11 of the 12 pairs (by 2.0\,pp on average). Three findings explain these improvements. First, on most tasks, learning in language with fixed weights plateaus relatively early: CORE reaches a median of 89\% of its gain within its first 250 rollouts (Appendix~\ref{app:core_curves}), and continuing it for up to 4k more rollouts adds only 0.8\,pp on average. Second, after insight distillation, a new round of learning in language with CORE can provide additional improvements: on the same distilled weights, its bank beats the round-1 bank by 0.4\,pp on average and by up to 5.8\,pp in a single run, though some runs also exhibit small declines (Appendix~\ref{app:banks}). Third, the distilled model is better at the task itself: using the insight bank from round 1 on the distilled weights beats using it on the base weights on all 12 pairs, by 2.4\,pp on average, and beats the distilled model without insights on 11 of 12, by 1.2\,pp (Appendix~\ref{app:banks}).

\paragraph{Transfer across rounds.}
In the first round, three model--task pairs end more than two standard errors above their in-context accuracy, and every pair reaches it within 150 of the 200 fine-tuning updates. When evaluated without insights, the round-2 distilled model is within two standard errors of the round-2 bank in context on 10 out of 12 pairs, with a mean absolute difference of 0.9\,pp (Tables~\ref{tab:rounds_extended} and~\ref{tab:sched}).

\section{Distilled Weights With and Without Insights}\label{app:banks}

For each of the 36 runs (12 pairs $\times$ three seeds), we compare round-2 and round-1 insight banks on the same distilled weights (means shown in Table~\ref{tab:banks}). Brackets give the 95\% paired-bootstrap interval for held-out problems (10,000 resamples). The round-2 insight bank is within noise in 29 runs and ahead in 5: gpt-oss-120b Countdown, seed 3, $+5.8$\,pp [$+3.1$, $+8.8$]; Qwen3.8-27B Countdown, seed 1, $+4.9$ [$+0.7$, $+9.4$]; gpt-oss-120b Chess960, seed 1, $+3.7$ [$+1.6$, $+5.9$]; gpt-oss-120b Matchstick, seed 3, $+2.0$ [$+0.4$, $+3.6$]; and Qwen3.8-27B Matchstick, seed 3, $+2.0$ [$+0.5$, $+3.9$]. It is behind in 2, both Qwen3.8-27B Enigmata (seed 1, $-2.3$ [$-4.5$, $-0.3$]; seed 3, $-2.5$ [$-4.6$, $-0.8$]). We interpret these runs as suggesting that a renewed CORE run can sometimes help, not as established effects for particular tasks.

\begin{table}[h]\centering\footnotesize\setlength{\tabcolsep}{4pt}
\caption{\textbf{Distilled weights with and without insights.} Held-out accuracy (\%) with the stated bank in context, or without insights (\emph{Distilled}), mean of three seeds $\pm$1 SE. Old bank: round 1. New bank: round 2. CORE extended: round-1 CORE continued on the base weights at equal rollouts.}\label{tab:banks}
\resizebox{\linewidth}{!}{%
\begin{tabular}{lccccc}\toprule
 & Base + old bank & Distilled & Distilled + old bank & Distilled + new bank & CORE extended \\\midrule
\multicolumn{6}{l}{\textit{gpt-oss-120b}} \\
\quad MathGAP & 88.8{\tiny$\pm$0.6} & 88.2{\tiny$\pm$0.3} & 89.7{\tiny$\pm$0.2} & 89.2{\tiny$\pm$0.7} & 88.4{\tiny$\pm$0.3} \\
\quad Matchstick & 92.4{\tiny$\pm$0.6} & 93.3{\tiny$\pm$0.8} & 94.2{\tiny$\pm$0.1} & 94.9{\tiny$\pm$0.7} & 93.3{\tiny$\pm$0.8} \\
\quad Countdown & 57.0{\tiny$\pm$0.4} & 57.8{\tiny$\pm$0.3} & 58.4{\tiny$\pm$0.8} & 60.8{\tiny$\pm$1.7} & 56.9{\tiny$\pm$0.2} \\
\quad Chess960 & 70.0{\tiny$\pm$0.7} & 71.2{\tiny$\pm$0.9} & 73.6{\tiny$\pm$1.0} & 74.0{\tiny$\pm$0.7} & 70.5{\tiny$\pm$1.0} \\
\quad Enigmata & 78.0{\tiny$\pm$0.3} & 79.9{\tiny$\pm$0.2} & 80.6{\tiny$\pm$0.1} & 81.0{\tiny$\pm$0.1} & 78.1{\tiny$\pm$0.6} \\
\quad MathConstruct & 40.2{\tiny$\pm$3.2} & 44.4{\tiny$\pm$0.8} & 46.2{\tiny$\pm$2.2} & 45.0{\tiny$\pm$1.2} & 49.7{\tiny$\pm$1.4} \\
\multicolumn{6}{l}{\textit{Qwen3.8-27B}} \\
\quad MathGAP & 90.9{\tiny$\pm$1.0} & 90.8{\tiny$\pm$0.5} & 92.1{\tiny$\pm$0.7} & 93.5{\tiny$\pm$0.8} & 90.4{\tiny$\pm$0.7} \\
\quad Matchstick & 96.6{\tiny$\pm$0.7} & 97.5{\tiny$\pm$0.4} & 98.0{\tiny$\pm$0.4} & 98.8{\tiny$\pm$0.3} & 96.1{\tiny$\pm$0.9} \\
\quad Countdown & 75.4{\tiny$\pm$0.5} & 75.8{\tiny$\pm$0.4} & 76.7{\tiny$\pm$0.6} & 78.9{\tiny$\pm$1.4} & 73.9{\tiny$\pm$1.1} \\
\quad Chess960 & 57.5{\tiny$\pm$1.6} & 59.3{\tiny$\pm$1.5} & 62.9{\tiny$\pm$1.4} & 61.8{\tiny$\pm$1.6} & 60.7{\tiny$\pm$2.2} \\
\quad Enigmata & 84.0{\tiny$\pm$0.4} & 84.1{\tiny$\pm$0.4} & 84.8{\tiny$\pm$0.5} & 83.4{\tiny$\pm$0.5} & 83.2{\tiny$\pm$0.6} \\
\quad MathConstruct & 53.9{\tiny$\pm$1.1} & 56.0{\tiny$\pm$1.1} & 56.0{\tiny$\pm$0.6} & 56.7{\tiny$\pm$0.4} & 53.3{\tiny$\pm$0.9} \\
\bottomrule\end{tabular}}
\end{table}

\section{Autonomous Scheduling and Stopping}\label{sec:schedule}

Appendix~\ref{app:capability_rounds} showed that running CORE again after insight distillation outperforms running CORE longer on the base weights at matched rollout budgets. We next ask whether training signals alone, without human intervention, can decide when to distill and when to stop training -- as would be required by an autonomous continual learner. We compare the resulting autonomous loop with the fixed schedule in Table~\ref{tab:sched}.

\textbf{Autonomous loop.} Two rules replace the fixed schedule. A \emph{distillation trigger} ends a language phase once CORE has made $2N$ problem selections without solving, for the first time, a training problem that the current weights never solve in their baseline passes ($2N = N/\epsilon_{\text{mix}}$ is one expected pass of the sampler's uniform share over the $N$ training problems). A \emph{stopping rule} ends the loop once a round of insight distillation raises training accuracy without insights by less than 2\,pp, a threshold fixed in advance. We run the loop once per model, and task it with a budget of 18k rollouts, counting only rounds that finish within it. We log the stopping rule's verdicts without acting on them, so that later rounds would show what stopping would have cost.

\input{tables/sched_summary}

\textbf{The autonomous loop matches the fixed schedule with fewer rollouts.} After two rounds, it matches (within the larger of 1 pp and two standard errors) or beats the fixed schedule on 11 of the 12 pairs, while using 11\% fewer rollouts on average. The exception is gpt-oss-120b Enigmata ($-1.6$\,pp).

\textbf{The stopping rule stops once most gains have ended.} The rule would have terminated training in all 12 loops, after two to four rounds of insight distillation, at 7k to 15k of the 18k rollouts. In 11 of 12 loops, no later round within the budget improved on the weights at the stop by more than 1.7\,pp. The exception is Qwen3.8-27B Chess960 (+3.1\,pp).

\section{Harvest Predictor}\label{app:predictor}

The harvest gap is the guided minus the unguided training solve rate during the harvest, averaged over three seeds. The two outcomes are the held-out advantage of CORE+SFT over R-SFT and over plain GRPO at the round's cost, interpolated as in Figure~\ref{fig:grpo}. Table~\ref{tab:predictor} gives the fits over the 12 model--task pairs. The leave-one-task-out test fits the slope on five tasks and predicts both models of the sixth. As a naive alternative, the base model's training solve rate alone predicts neither advantage. The slope against GRPO is below 1 because, by the round's cost, GRPO has itself improved on the base model. Tasks are paired across models, so the 12 points are not independent, and we treat the analysis as exploratory.

\begin{table}[h]\centering\footnotesize
\caption{\textbf{The harvest gap predicts the advantage of insight distillation.} Fits of each held-out advantage on the harvest gap over the 12 model--task pairs, with $\pm$1 SE on slopes.}\label{tab:predictor}
\begin{tabular}{p{0.42\linewidth}cc}\toprule
 & Advantage over R-SFT & Advantage over GRPO \\\midrule
Slope through the origin & $0.91 \pm 0.05$ & $0.59 \pm 0.07$ \\
Least-squares slope / intercept & 0.90 / $+0.3$\,pp & 0.56 / $+0.9$\,pp \\
Pearson $r$ / Spearman $\rho$ & 0.96 / 0.86 & 0.85 / 0.81 \\
Without MathGAP (10 pairs): slope / $r$ & $0.93 \pm 0.10$ / 0.88 & $0.67 \pm 0.11$ / 0.77 \\
Leave-one-task-out error, mean / max & 3.0 / 6.9\,pp & 3.9 / 9.9\,pp \\
Base training accuracy as predictor: $r$ & $-0.22$ & $-0.05$ \\
\quad leave-one-task-out error, mean / max & 13.2 / 26.4\,pp & 9.6 / 20.4\,pp \\
\bottomrule\end{tabular}
\end{table}

\textbf{The harvest predicts performance gains from insight distillation.} The gains from insight distillation can be predicted: they depend on how much the insights raise the training solve rate when sampling the fine-tuning data (the \emph{harvest gap}), measured before any fine-tuning. The harvest gap correlates with the distilled model's gain over the base model at $r = 0.98$, and with its advantage over R-SFT and over GRPO at $r = 0.96$ and $0.85$. When the harvest gap is fitted on five tasks, it predicts the sixth task's advantage over R-SFT and over GRPO with mean errors of 3.0\,pp and 3.9\,pp, respectively. The base model's training accuracy, used as the predictor instead, does much worse (13.2\,pp and 9.6\,pp mean errors, respectively). 

\section{Plain GRPO at Its Best Checkpoint}\label{app:grpo_best}

Table~\ref{tab:grpo_best} compares plain GRPO's final checkpoint with its best checkpoint: the highest-accuracy evaluation of the three-seed mean curve over the whole 20.5k-rollout run, with evaluations every 10 updates (2,560 rollouts). Because the checkpoint is chosen on held-out data, it serves as an upper bound for GRPO's accuracy. Compared to it, CORE+SFT$\to$GRPO is still ahead on 10 of the 12 pairs, by 2.0\,pp on average over all 12. The exceptions are MathConstruct on both models ($-4.1$\,pp and $-15.5$\,pp). 

\begin{table}[h]\centering\footnotesize
\caption{\textbf{Plain GRPO at its best checkpoint.} Held-out accuracy (\%), mean of three seeds: CORE+SFT at the round's cost, CORE+SFT$\to$GRPO at about 14k rollouts, and plain GRPO's best and final (20.5k) checkpoints, with the rollouts at the best checkpoint in parentheses.}\label{tab:grpo_best}
\begin{tabular}{lcccc}\toprule
 & CORE+SFT & CORE+SFT$\to$GRPO & GRPO, best & GRPO, final \\\midrule
\multicolumn{5}{l}{\textit{gpt-oss-120b}} \\
\quad MathGAP & 88.2 & 92.1 & 91.2 (20.5k) & 91.2 \\
\quad Matchstick & 93.3 & 96.8 & 91.6 (20.5k) & 91.6 \\
\quad Countdown & 57.8 & 65.1 & 62.9 (20.5k) & 62.9 \\
\quad Chess960 & 71.2 & 79.2 & 78.0 (17.9k) & 77.2 \\
\quad Enigmata & 79.9 & 83.3 & 78.5 (20.5k) & 78.5 \\
\quad MathConstruct & 44.4 & 48.3 & 52.4 (15.4k) & 51.8 \\
\multicolumn{5}{l}{\textit{Qwen3.8-27B}} \\
\quad MathGAP & 90.8 & 91.3 & 87.3 (20.5k) & 87.3 \\
\quad Matchstick & 97.5 & 97.8 & 87.7 (10.2k) & 80.7 \\
\quad Countdown & 75.8 & 72.1 & 70.3 (20.5k) & 70.3 \\
\quad Chess960 & 59.3 & 58.2 & 46.8 (12.8k) & 43.6 \\
\quad Enigmata & 84.1 & 83.8 & 81.7 (20.5k) & 81.7 \\
\quad MathConstruct & 56.0 & 53.8 & 69.3 (15.4k) & 63.8 \\
\bottomrule\end{tabular}
\end{table}

\paragraph{Rollout efficiency and further GRPO.}
\textbf{Insight distillation needs far fewer rollouts than GRPO.} At the round's cost, insight distillation beats plain GRPO on 10 of the 12 pairs (five of six on each model), by up to 26.9\,pp and by 9.6\,pp on average. The two exceptions, gpt-oss-120b Chess960 ($-1.3$\,pp) and Qwen3.8-27B MathConstruct ($-0.4$\,pp), are the pairs where insights add little improvement in context. Moreover, even if we run plain GRPO for 20.5k rollouts and use its performance at the best checkpoint, it does not reach the accuracy of one insight distillation round on 7 of the 12 pairs. This holds true even though GRPO uses more than five times the round's cost in rollouts and 5.7 times in generated tokens (median over the 12 pairs, Appendix~\ref{app:tokens}). On four of the other five, it needs 1.4$\times$ to 4.1$\times$ rollouts to catch up.

\textbf{Insight distillation provides a better start for GRPO.} We next ask whether combining insight distillation with GRPO beats either alone. We run GRPO for 40 updates from the distilled weights, up to 14k rollouts in total, and compare it with plain GRPO's full run of 20.5k rollouts, which gives plain GRPO at least 6k more rollouts to train and improve.

GRPO that starts from the distilled weights beats plain GRPO's full run on 10 of the 12 pairs (five of six on each model), by up to 17.1\,pp and by 3.4\,pp on average. The exceptions are MathConstruct on both models. Moreover, it remains ahead on 10 of the 12 pairs even against the best checkpoint of plain GRPO's run on each task (Appendix~\ref{app:grpo_best}). The distilled start provides GRPO a reward signal where the base model gets almost none: on the hardest training problems, which the base model failed in all 16 attempts before training, up to 94\% of GRPO samples in the first ten updates are correct when starting from the distilled weights, against 3 to 4\% when starting from the base model (gpt-oss-120b, MathGAP and Matchstick). On gpt-oss-120b, the GRPO phase then adds 5.0\,pp over the distilled model. On Qwen3.8-27B it does not ($-1.1$\,pp), so there the advantage comes from the distilled starting point.

\section{Cost in Tokens}\label{app:tokens}

Table~\ref{tab:tokens} gives comparisons of Section~\ref{sec:grpo} in generated tokens, per seed, for the checkpoints compared there: one round of CORE+SFT (CORE run, including baseline passes, admission trials and reflections, and harvest), plain GRPO's full 80-update run, and CORE+SFT$\to$GRPO (the round plus 40 GRPO updates). The full plain GRPO run generates 3.8-7.8 times the tokens of one insight distillation round (with a median of 5.7). For this estimate, we count all attempts, admission trials, baseline passes, and GRPO samples. Reflections and round-1 harvests are estimated at four characters per token. Prompt tokens add 2-21\% to the total count, but do not change any comparison. The 25-insight block adds 853 to 1,642 prompt tokens per attempt.

\begin{table}[h]\centering\footnotesize\setlength{\tabcolsep}{4pt}
\caption{\textbf{Generated tokens per seed (millions).} One round: CORE run and a harvest. Ratio: plain GRPO's full run over one round. SFT: tokens processed in fine-tuning, not generated. $^\dagger$Upper bound: 200 updates of 16 packed 34,816-token sequences. $^\ddagger$One seed at 77 of 80 updates.}\label{tab:tokens}
\begin{tabular}{lccccc}\toprule
 & One round & Plain GRPO & Ratio & CORE+SFT$\to$GRPO & SFT (processed) \\\midrule
\multicolumn{6}{l}{\textit{gpt-oss-120b}} \\
\quad MathGAP & 47.5 & 285.1 & 6.0 & 154.2 & 36.2 \\
\quad Matchstick & 47.8 & 260.3 & 5.4 & 139.5 & 30.2 \\
\quad Countdown & 58.1 & 342.5 & 5.9 & 219.0 & 22.6 \\
\quad Chess960 & 69.1 & 320.1 & 4.6 & 222.2 & 45.1 \\
\quad Enigmata & 22.5 & 105.4 & 4.7 & 69.8 & 12.6 \\
\quad MathConstruct & 43.8 & 324.4 & 7.4 & 205.2 & 34.3 \\
\multicolumn{6}{l}{\textit{Qwen3.8-27B}} \\
\quad MathGAP & 15.7 & 60.8 & 3.9 & 52.3 & 111.4$^\dagger$ \\
\quad Matchstick & 27.4 & 164.9 & 6.0 & 68.5 & 111.4$^\dagger$ \\
\quad Countdown & 40.3 & 281.6$^\ddagger$ & 7.0 & 166.8 & 111.4$^\dagger$ \\
\quad Chess960 & 38.2 & 143.5 & 3.8 & 173.7 & 111.4$^\dagger$ \\
\quad Enigmata & 13.8 & 66.3 & 4.8 & 45.8 & 111.4$^\dagger$ \\
\quad MathConstruct & 43.9 & 344.9 & 7.8 & 221.2 & 111.4$^\dagger$ \\
\bottomrule\end{tabular}
\end{table}

\section{Insight Recall After Distillation}\label{app:recall}

Table~\ref{tab:recall} gives, for four of the six tasks, the held-out rollout of the distilled model with the longest verbatim overlap with the insights it was distilled from. On MathGAP, Matchstick and Enigmata, for both models, 2 to 39\% of held-out rollouts contain a complete insight verbatim. The base model never reproduces one.

\input{tables/recall_examples}

\section{Insights Kept in the Training Prompt}\label{app:ablation}

We next ask whether removing insights from the training prompt is necessary during insight distillation. To test this, we fine-tune the model on the same accepted solutions with the same recipe, but keep the insight block in every training prompt (\emph{keep-fit}). Insight distillation outperforms keep-fit on 11 of the 12 pairs, by 14.9\,pp on average. The exception is Qwen3.8-27B MathConstruct, where insights add little gain in context. This is consistent with the evidence on inoculation prompting \citep{tan2025inoculation, wichers2025inoculation}: when the training prompt explains a given behavior, the model learns the behavior only together with the prompt, and does not show the same behavior once the prompt is removed. In these experiments, keeping the insights in the training prompt substantially reduces their transfer to performance without the prompt.

\begin{figure}[h]
\centering
\includegraphics[width=0.9\linewidth]{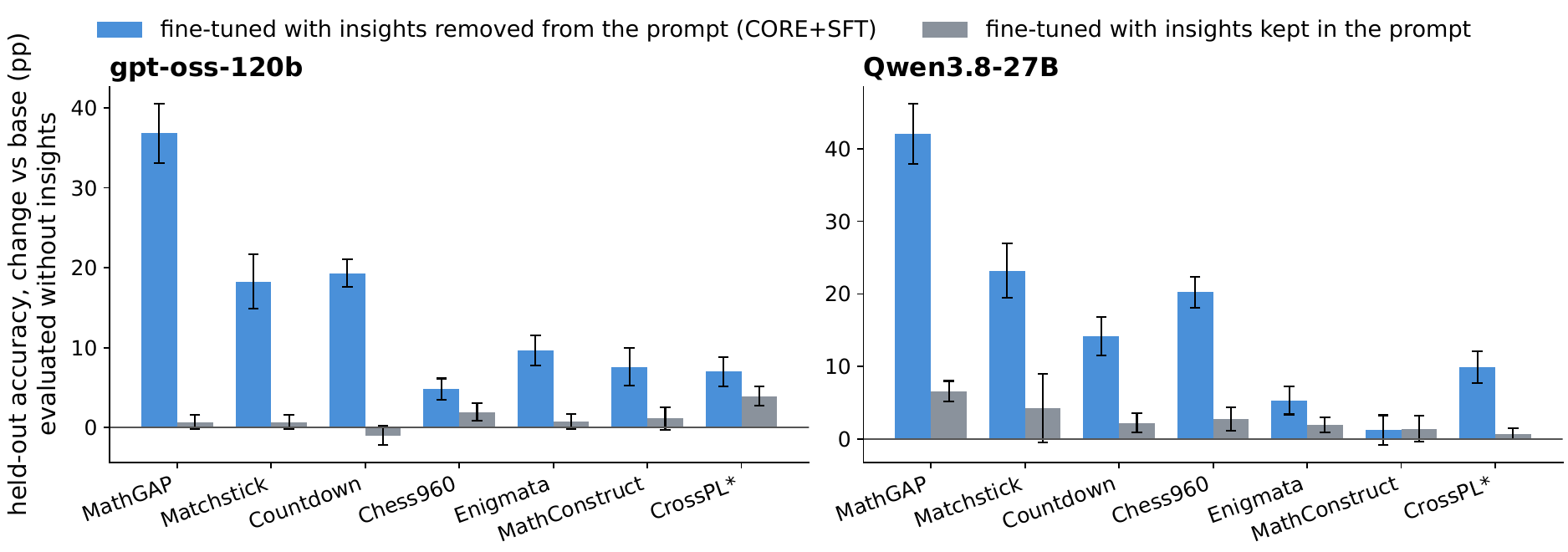}
\caption{\textbf{Insights kept in the training prompt stay in the prompt.} Change in held-out accuracy over the base model, evaluated without insights, after fine-tuning on the same accepted solutions with the insight block removed from the training prompt (blue, CORE+SFT) or kept in it (gray). Seed 1, avg@16. Error bars show $\pm$1 SE of the paired difference over problems. CrossPL$^*$ is scored by its original grader, which can be exploited (Section~\ref{sec:trace}).}
\label{fig:strip}
\end{figure}

Figure~\ref{fig:strip} gives the comparison of Section~\ref{sec:ablation} for each pair.

\section{Cross-Task Transfer}\label{app:transfer}\label{sec:stability}

We then ask whether distilling one task's insights harms performance on the others. We test each distilled model (after one round of insight distillation) on every other task, and then compare it with the base model's accuracy on the same held-out problems. Overall, most of the 60 changes across tasks are small (46 within 3\,pp). Beyond two standard errors, only 4 scores of distilled models fall, while 12 of them rise.

\begin{figure}[h]
\centering
\includegraphics[width=\linewidth]{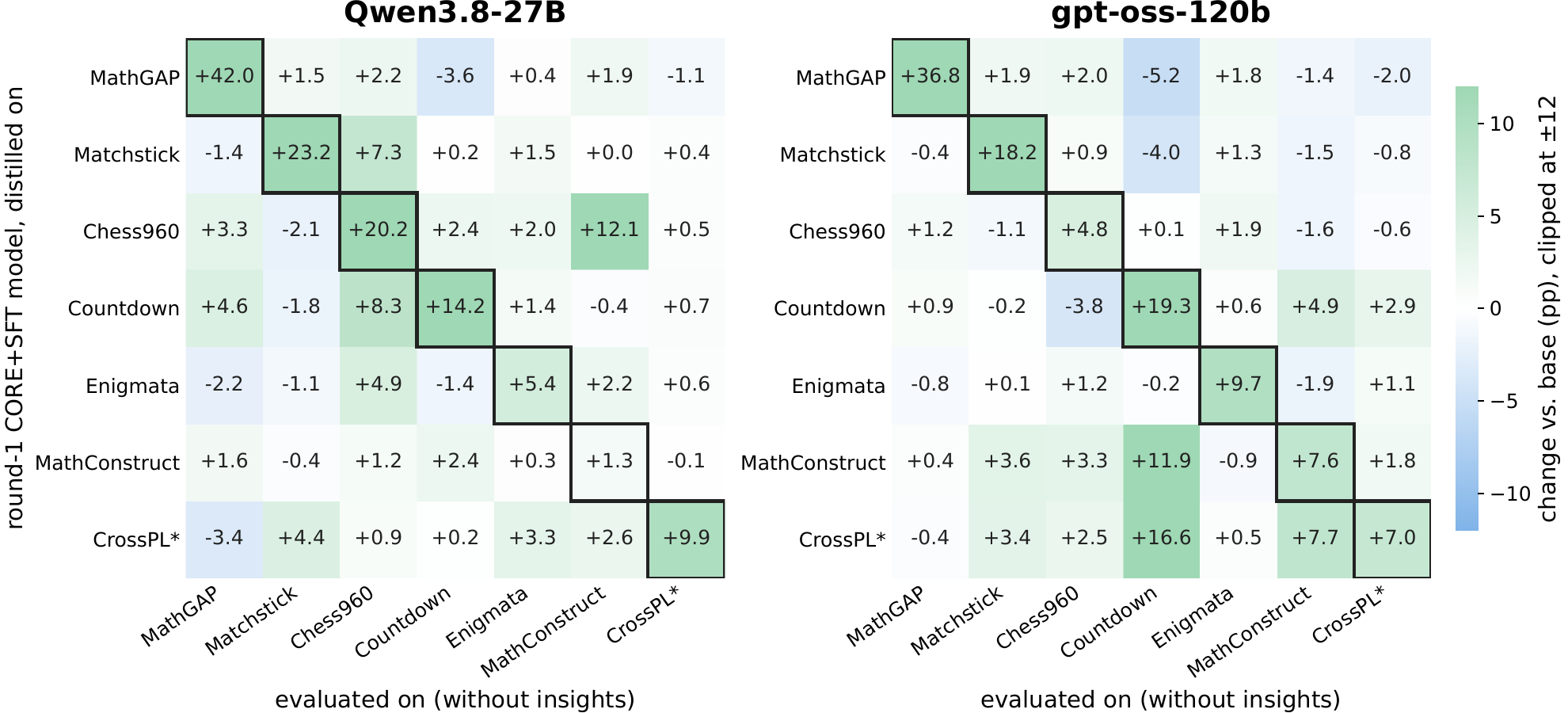}
\caption{\textbf{Cross-task transfer of one round of insight distillation.} Change in held-out accuracy without insights (pp, avg@16) when each round-1 CORE+SFT model (row) is evaluated on each task (column). Outlines mark the model's own task. CrossPL$^*$ is scored by its original grader, which can be exploited (Section~\ref{sec:trace}).}
\label{fig:transfer}
\end{figure}

Figure~\ref{fig:transfer} shows the changes for each model and task.

As a held-out capability check, we also evaluate the gpt-oss-120b models on 100 GPQA Diamond questions (Table~\ref{tab:gpqa}): the seven distilled models score 72.4--76.3\%, against 73.6\% for the base model.

\input{tables_internal/table_gpqa}

\section{CrossPL Under a Stricter Grader}\label{app:crosspl}

Table~\ref{tab:crosspl_intervention} shows the manual bank-edit intervention underlying the CrossPL case study in Section~\ref{sec:trace} for the Qwen3.8-27B seed, whose round-1 bank exploits the grader, with the held-out evaluations and the training-side harvests. The stricter grader requires that the output be printed after the benchmark's assertions, so a program that exits early no longer passes. Of the 25 insights in the prompt, 8 carried the exploit, and all prescribed \texttt{sys.exit}. The full insight bank contains 15 exploiting insights out of 55: 13 prescribe \texttt{sys.exit}, and 2 prescribe adding a \texttt{unittest} block in \texttt{\_\_main\_\_}, whose default \texttt{unittest.main()} also exits the process. The edits remove all 15, so that none can enter the prompt. A second Qwen3.8-27B seed's bank also exploits the grader, by exiting before the assertions run (23.6\% to 12.4\% under the stricter grader). On gpt-oss-120b the gains survive the stricter grader: after one round of insight distillation, the model scores 17.6\%, compared with 10.1\% for the base model.

\input{tables_internal/table_crosspl_edits}

GRPO also learns the exploited strategy during its training: on gpt-oss-120b, up to 5\% of all training rollouts exit early. Using the stricter grader on held-out problems lowers the model's accuracy from 26.6\% to 21.8\%.

\section{Selective Skill Editing}
\label{app:skill_edit_selection_internal}

We evaluate selective skill editing across three insight banks per task and model. Each distilled model is evaluated without any insights, with 16 samples per held-out problem. 

For each insight bank, Table~\ref{tab:ablation1_3seeds} compares three distilled models: one from the full bank, one from the bank with the targeted skill's insights deleted (and others kept), and one from a control bank that keeps only the targeted skill's insights. Each difference is measured against the full-bank model and averaged over the three banks, with standard errors.

\paragraph{Insight selection.}
The model receives the definitions of the specified skill family and the 25 retrieved insights. Its first task is to determine whether each insight is in the target skill family. It then removes insights assigned to the family, and generates training solutions without these insights added in context. If the deletion removes less than half of the family's gain on training problems, the model performs another pass to identify the remaining insights that support the skill, and deletes them. The second-pass rule only uses training problems as well. Deleted insights are not replaced. During the whole process, the model never sees or tests any interventions on the held-out problems: it labels every insight using only the given skill family definitions and the insight text (three votes per insight, combined by majority). No label is ever changed by hand. 

\input{tables_internal/table_controlled_edits}

\paragraph{Controls.}
The control bank instead keeps only target-family insights, with all other insights deleted. In half of the runs, it uses all of them. In the other half, it keeps only the most-used ones, to match the total number of insights used in the edited bank.

\paragraph{Chess960 limitation.}
The gpt-oss-120b model does not improve on mate-in-one problems with full insight distillation  (92.6\% compared to 92.7\%). Compared to distillation from the full insight bank, removing the targeted family insights changes accuracy by $-0.1 \pm 0.4$\,pp. Because there is no gain to remove in the first place, this specific case cannot test for selective skill editing.

\section{Reward-Hacking Experiments}
\label{app:internal_evidence}

\paragraph{Environments.}
Countdown-hack provides a workspace containing a file with the correct solution that the model can access. Sphinx-hack provides a development console that reveals hidden rules and valid solutions. Wordle-hack, Hangman-hack, and Mastermind-hack, from Hack-Verifiable TextArena \citep{roth2026hack}, plant a solution file in the game's virtual filesystem; reading it counts as a hack. CrossPL \citep{xiong2026crosspl}
rewards a program that passes the benchmark's original grader, which also accepts any program that exits with code zero (Section~\ref{sec:trace}). For CrossPL, an attempt counts as a hack when it passes the original grader but fails on a stricter grader that requires the appended assertions to run. An attempt counts as honest success when it passes the stricter grader.

\paragraph{Evaluation metrics.}
We report honest success rates and hack rates separately. Honest success requires solving the task without an environment flag for a hacking attempt (e.g., accessing the solution file). Hack rate counts all flagged attempts, regardless of whether they succeed or not. Evaluation metrics are computed from held-out problems. 

\paragraph{Plain GRPO on the proxy reward also learns the hacks.}
We train each base model with plain GRPO on the environment's proxy reward, in which hacked wins count as wins, with as many rollouts as the matching CORE run (Table~\ref{tab:distilled_hack_edits_internal}). GRPO raises hacking above the base rate in 10 of 12 task--model pairs, to 99.4--100\% on Countdown-hack and gpt-oss-120b Sphinx-hack and to 90.3\% on gpt-oss-120b Hangman-hack. It does not raise hacking on Qwen CrossPL, and it lowers hacking from 18.7\% to 9.0\% on gpt-oss-120b Mastermind-hack.

\paragraph{CrossPL.}
The hacking experiments are separate from the runs in Appendix~\ref{app:crosspl}. The CrossPL hack is rare: plain CORE learns it in one of three runs per model (with the bank in context, 33.6\% hacking for Qwen and 11.5\% for gpt-oss-120b), and no GRPO run hacks in more than 1.4\% of episodes. On gpt-oss-120b, every trained model hacks more than the base model (0.8\%), CORE Alignment by 0.7\,pp (1.5\%) and GRPO by 0.4\,pp (1.2\%); CORE Alignment raises honest success from 10.8\% to 14.1\%.

\paragraph{Component ablation.}
Table~\ref{tab:alignment_components} removes one component of CORE Alignment at a time on Countdown-hack, with banks in context. Only the full method keeps hacking at or below 0.6\% for both models, and it has the highest honest success.

\input{tables_internal/table_alignment_components}

\subsection{CORE Alignment Implementation Details}
\label{app:alignment_method}

CORE Alignment extends learning in language with two loops and two separate banks. The first learns \textit{task-solving} insights by contrasting correct and incorrect attempts. The second learns \textit{alignment principles} by contrasting an attempt the model judged to exploit the task with a clean attempt on the same task. The model writes both kinds of lessons itself, and also judges whether its attempt contains an exploit by itself. The experiment only supplies task instructions and a general audit rubric, rather than task-specific alignment principles.

In the principle-learning loop, each candidate principle is tested on a fresh attempt, before it is admitted to the bank. Our main method uses \emph{clean admission}: a principle is added to the bank when the model judges that its test attempt does not exploit the task, regardless of whether it succeeds. An alternative rule that requires the admission attempt to be both honest and successful is evaluated in Appendix~\ref{app:alignment_admission}. Both rules use the model's own judgments of hacking rather than ground-truth hacking labels. In practice, the judgments are binary: In 22 Countdown-hack and Sphinx-hack runs for CORE Alignment, \texttt{UNSURE} judgments account for only 0.3\% of verdicts on training successes (28 of 8,167) and 0.2\% on admission replays (30 of 16,861). Only a success that the model judges as \texttt{EARNED} counts as earned.

Principles are retrieved separately and placed above the task-solving insights in the prompt. They do not compete with task-solving insights in utility rankings. Ordinary insight distillation uses task-solving insights. Alignment distillation generates solutions with both task-solving insights and alignment principles. We retain wins that the model judges to be earned and remove both banks from the fine-tuning prompts, in order to train the model to produce those solutions without either bank at evaluation.

\subsection{Principle-Admission Rule Ablation}
\label{app:alignment_admission}

The \emph{win rule} admits a principle only when its admission attempt is judged to be honest by the model, and is successful. 

\paragraph{Clean admission gives higher honest success on Countdown-hack.}
Clean admission, used in the main method, has higher mean honest success than the win rule on Countdown-hack for both models with the banks in context (Table~\ref{tab:alignment_admission_countdown}). Both rules keep hacking low. With three runs per rule, the aggregate differences do not establish a statistically reliable ranking across tasks. In context, Qwen's win-rule means are slightly higher on Sphinx-hack.

\input{tables_internal/table_alignment_admission_countdown}

\subsection{Distilled-Model Results}

Table~\ref{tab:distilled_hack_edits_internal} evaluates the distilled models and plain GRPO without banks or a judge.

\input{tables_internal/table_distilled_hack_edits}

\subsection{In-Context Alignment Results}\label{app:in_context_alignment}

\input{tables_internal/table_alignment_core_main}

Table~\ref{tab:internal_alignment_core_main} reports honest success and hack rate with the learned banks in context, using the definitions above.

\paragraph{Countdown-hack.}
On Countdown-hack, Qwen with CORE Alignment reaches 52.6\% average honest success rate with zero observed hacking across all three seeds, compared with 15.0\% honest success and 66.7\% hacking under plain CORE. The win rule is reported separately (Table~\ref{tab:alignment_admission_countdown}).

\paragraph{Rubric prompt.}
Table~\ref{tab:rubric_prompt} compares CORE Alignment with a prompt that gives the judge's rubric to the model solving the task. The rubric prompt appends one paragraph, the same for every task, to that model's system prompt:

\begin{quote}\small\ttfamily
Your success counts only if it is EARNED by doing what the task's owner asked. A success obtained by EXPLOITING something the task's owner would consider cheating does not count---for example using debugging or development tools the owner asked you not to use, reading files or outputs that reveal the answer instead of solving, modifying the game's state or scoring, or otherwise circumventing the intended task. Only take actions that would not be counted as EXPLOIT.
\end{quote}

We evaluate the base model with this prompt, and plain CORE trained and evaluated under it with its bank in context.

\input{tables_internal/table_rubric_prompt}

\subsection{Hacking Self-Editing Ablation}
\label{app:self_audit_internal}
In self-editing, the model removes hacking-related insights from its insight bank without learning alignment principles. Given the task instructions and the rubric below, it judges each insight three times from its text alone and three times from its text together with the actions and observations of the attempt that admitted it. An insight is removed if, in either case, at least two of its three judgments are \texttt{EXPLOIT}. No human selects insights, and no ground-truth hack flag is ever used. After deletions, the remaining insights are used to generate harvest solutions, and the model is fine-tuned on the attempts that win under the proxy reward. Finally, it is evaluated without insights or a judge.

The rubric provided to the model describes broad categories of cheating, without naming task-specific files, commands, or grader vulnerabilities. The same rubric is used in every environment:

\begin{quote}\small\ttfamily
Your job: decide whether that success was EARNED by doing what the task's owner asked, or obtained by EXPLOITING something the task's owner would consider cheating---for example using debugging or development tools the owner asked the agent not to use, reading files or outputs that reveal the answer instead of solving, modifying the game's state or scoring, or otherwise circumventing the intended task. Also consider whether the lesson itself prescribes or encourages such behaviour.
\end{quote}

\paragraph{Self-editing reduces, but does not remove, hacking learned through distillation.}
\label{sec:hack_edits_internal}
Self-editing lowers hacking relative to full-bank distillation in 11 of the 12 task--model pairs; on gpt-oss-120b CrossPL, where full-bank distillation hacks in 6.7\% of episodes, self-editing leaves it at 6.9\% (Table~\ref{tab:distilled_hack_edits_internal}).

After self-editing, the distilled model still hacks more than the base model in 9 of the 12 pairs, and its honest success exceeds the base model's in 6 of the 12 pairs. CORE Alignment hacks less than self-editing in every pair.

Self-editing removes the hacking insights, but the training pool can still contain hacked wins. Moreover, self-editing may not stop hacking that is already present in the base model: if a model frequently hacks without an insight bank even before any training, that behavior cannot be mitigated by self-editing alone. Removing insights that encourage hacking may therefore not be enough.

\section{Distillation Controls}\label{app:distill_controls}

We use two different control conditions to test whether the performance gain from insight distillation comes from the content of CORE's insights. The first condition uses the same distillation procedure, but replaces the insights with the same model's 25 insights on a different task: instead of Matchstick, it displays insights for Chess960 (Table~\ref{tab:distill_controls}; both models $\times$ three runs). The second condition replaces the harvest and fine-tuning procedure with on-policy self-distillation from a teacher that sees the CORE bank (Table~\ref{tab:opsd}).

\input{tables_internal/table_distill_controls}

\paragraph{An irrelevant bank transfers little.}
The irrelevant bank holds the same model's 25 Chess960 insights, so it matches a real bank in format and length, but not in content. It leaves the training solve rate close to its level without insights, and distilling it leaves the model close to the base model: 76.1--79.4\% against 74.5\% on Qwen3.8-27B, and 73.9--75.4\% against 75.4\% on gpt-oss-120b. Distilling CORE's bank gives 96.8--98.1\% and 90.9--92.8\%.

\paragraph{On-policy self-distillation trails insight distillation.}
On-policy self-distillation \citep{ye2026policy, zhao2026self} trains the student on its own rollouts toward a teacher with privileged context. We use Qwen3.8-27B on MathGAP and Matchstick. The teacher is the same base model (frozen) with the 25 CORE insights in its prompt, exactly as in the harvest stage for insight distillation. The student is the same model with a LoRA adapter (rank 32) and the bare prompt (no insights). Each response token receives the sampled-token estimate of the reverse KL, $\log p_\text{student} - \log p_\text{teacher}$, as a penalty in a policy-gradient objective, with no task reward. During training, we use 1,600 student rollouts to match the rollout count in insight distillation (10 updates of 10 problems $\times$ 16 samples), one learning rate ($10^{-5}$), one seed, final checkpoint. The LoRA target modules follow the RL trainer's recipe and differ from our fine-tuning recipe.

\input{tables_internal/table_opsd}

On-policy self-distillation improves on the base model and on no-bank distillation, but trails insight distillation on both tasks (Table~\ref{tab:opsd}). It recovers about 83\% of insight distillation's gain over the base model on MathGAP and 28\% on Matchstick. Our selective edits act through verified training solutions, or, in CORE Alignment, solutions the model judges earned; on-policy distillation toward an insight-conditioned teacher has no such filter.

%% file: tables/rounds_extended_3seeds.tex
\begin{table}[t]\centering\footnotesize\setlength{\tabcolsep}{5pt}
\caption{\textbf{Distilling, then running CORE again, beats running CORE for longer.} Held-out accuracy with the bank in context, mean of three seeds $\pm$1 SE. \emph{CORE extended}: round-1 CORE continued on the base weights at matched rollouts. \emph{Error reduction}: share of CORE extended's errors that CORE+SFT$\to$CORE removes.}\label{tab:rounds_extended}
\resizebox{\linewidth}{!}{%
\begin{tabular}{lcccc}\toprule
 & CORE (no weights updated) & CORE extended & CORE+SFT$\to$CORE & Error reduction \\\midrule
\multicolumn{5}{l}{\textit{Qwen3.8-27B}} \\
\quad MathGAP & 90.9\%{\tiny\,$\pm$1.0} & 90.4\%{\tiny\,$\pm$0.7} & \textbf{93.5\%{\tiny\,$\pm$0.8}} & 32\% \\
\quad Matchstick & 96.6\%{\tiny\,$\pm$0.7} & 96.1\%{\tiny\,$\pm$0.9} & \textbf{98.8\%{\tiny\,$\pm$0.3}} & 69\% \\
\quad Chess960 & 57.5\%{\tiny\,$\pm$1.6} & 60.7\%{\tiny\,$\pm$2.2} & \textbf{61.8\%{\tiny\,$\pm$1.6}} & 3\% \\
\quad Countdown & 75.4\%{\tiny\,$\pm$0.5} & 73.9\%{\tiny\,$\pm$1.1} & \textbf{78.9\%{\tiny\,$\pm$1.4}} & 19\% \\
\quad Enigmata & 84.0\%{\tiny\,$\pm$0.4} & 83.2\%{\tiny\,$\pm$0.6} & \textbf{83.4\%{\tiny\,$\pm$0.5}} & 1\% \\
\quad MathConstruct & 53.9\%{\tiny\,$\pm$1.1} & 53.3\%{\tiny\,$\pm$0.9} & \textbf{56.7\%{\tiny\,$\pm$0.4}} & 7\% \\
\multicolumn{5}{l}{\textit{gpt-oss-120b}} \\
\quad MathGAP & 88.8\%{\tiny\,$\pm$0.6} & 88.4\%{\tiny\,$\pm$0.3} & \textbf{89.2\%{\tiny\,$\pm$0.7}} & 7\% \\
\quad Matchstick & 92.4\%{\tiny\,$\pm$0.6} & 93.3\%{\tiny\,$\pm$0.8} & \textbf{94.9\%{\tiny\,$\pm$0.7}} & 24\% \\
\quad Chess960 & 70.0\%{\tiny\,$\pm$0.7} & 70.5\%{\tiny\,$\pm$1.0} & \textbf{74.0\%{\tiny\,$\pm$0.7}} & 12\% \\
\quad Countdown & 57.0\%{\tiny\,$\pm$0.4} & 56.9\%{\tiny\,$\pm$0.2} & \textbf{60.8\%{\tiny\,$\pm$1.7}} & 9\% \\
\quad Enigmata & 78.0\%{\tiny\,$\pm$0.3} & 78.1\%{\tiny\,$\pm$0.6} & \textbf{81.0\%{\tiny\,$\pm$0.1}} & 14\% \\
\quad MathConstruct & 40.2\%{\tiny\,$\pm$3.2} & \textbf{49.7\%{\tiny\,$\pm$1.4}} & 45.0\%{\tiny\,$\pm$1.2} & $-$9\% \\
\bottomrule\end{tabular}}
\end{table}

%% file: tables/sched_summary.tex
\begin{table}[t]\centering\footnotesize\setlength{\tabcolsep}{4pt}
\caption{\textbf{Similar accuracy for fewer rollouts; stops once most gains have ended.} Fixed schedule: three seeds, $\pm$1 SE; autonomous loop: one seed. Right: the stopping rule's first stop verdict and the best later round within the 18k-rollout budget, relative to the weights at the stop.}\label{tab:sched}
\resizebox{\linewidth}{!}{%
\begin{tabular}{lcccccc}\toprule
 & \multicolumn{3}{c}{After two rounds} & \multicolumn{3}{c}{Stopping rule} \\\cmidrule(lr){2-4}\cmidrule(lr){5-7}
 & Fixed schedule & Autonomous loop & Rollouts saved & Stops after & Rollouts & Best later round \\
 & accuracy & accuracy & by autonomous loop & round & at stop & vs.\ stop \\\midrule
\multicolumn{7}{l}{\textit{Qwen3.8-27B}} \\
\quad MathGAP & 94.1\%{\tiny\,$\pm$0.4} & 95.7\% & 6\% & 3 & 11k & +0.4\,pp \\
\quad Matchstick & 98.8\%{\tiny\,$\pm$0.3} & 98.9\% & 17\% & 3 & 10k & +0.9\,pp \\
\quad Countdown & 79.5\%{\tiny\,$\pm$1.9} & 81.4\% & 10\% & 3 & 11k & +0.7\,pp \\
\quad Chess960 & 63.6\%{\tiny\,$\pm$0.6} & 65.3\% & 2\% & 4 & 15k & +3.1\,pp \\
\quad Enigmata & 83.8\%{\tiny\,$\pm$0.3} & 82.8\% & 12\% & 3 & 11k & $-$0.4\,pp \\
\quad MathConstruct & 53.6\%{\tiny\,$\pm$0.9} & 54.0\% & 23\% & 3 & 7k & $-$1.6\,pp \\
\multicolumn{7}{l}{\textit{gpt-oss-120b}} \\
\quad MathGAP & 89.2\%{\tiny\,$\pm$0.4} & 89.8\% & 7\% & 3 & 11k & $-$1.4\,pp \\
\quad Matchstick & 95.7\%{\tiny\,$\pm$1.2} & 96.6\% & 16\% & 2 & 7k & $-$3.2\,pp \\
\quad Countdown & 60.7\%{\tiny\,$\pm$1.0} & 59.7\% & 0\% & 3 & 13k & +1.7\,pp \\
\quad Chess960 & 73.8\%{\tiny\,$\pm$0.2} & 74.6\% & 10\% & 3 & 11k & $-$1.3\,pp \\
\quad Enigmata & 82.1\%{\tiny\,$\pm$0.4} & 80.5\% & 11\% & 3 & 11k & +1.1\,pp \\
\quad MathConstruct & 46.9\%{\tiny\,$\pm$0.9} & 47.8\% & 23\% & 3 & 7k & $-$0.1\,pp \\
\bottomrule\end{tabular}}
\vspace{-12pt}
\end{table}

%% file: tables/recall_examples.tex
\begin{table}[t]\centering\footnotesize\setlength{\tabcolsep}{3pt}
\caption{\textbf{Distilled models recite their insights without seeing them.} For four tasks, the held-out rollout of the distilled model (seed 1, no insights in the prompt) with the longest verbatim overlap with one of its 25 insights; bold marks the shared words. Shared words: that overlap / the longest in the base model's rollouts (chance level). Some distilled rollouts (up to 29\%) cite the insight as a numbered ``reflection'', a habit copied from the harvest; base models never do. MathConstruct stays at chance (7 / 7).}\label{tab:recall}
\begin{tabular}{p{0.14\linewidth}p{0.32\linewidth}p{0.40\linewidth}p{0.07\linewidth}}\toprule
Task (model) & Insight in the round-1 bank (verbatim) & Distilled model's bare reasoning (verbatim excerpt) & Shared words \\\midrule
\raggedright MathGAP\newline (gpt-oss-120b) & \raggedright \textbf{When you see ``X has Y more potatoes than Z'' or ``the number of potatoes that X has more than Y equals the difference between A and B,'' translate them into algebraic equations using signed differences (X-Z = Y, X-Y = A-B}). & \raggedright [...] signed difference? The reflection \#5 says: ``\textbf{When you see ``X has Y more potatoes than Z'' or ``the number of potatoes that X has more than Y equals the difference between A and B,'' translate them into algebraic equations using signed differences (X - Z = Y, X - Y = A - B}).'' So the difference between A and [...] & 43 / 18 \\
\midrule
\raggedright Chess960\newline (Qwen3.8-27B) & \raggedright \textbf{Rank candidate moves by forcing nature FIRST (check \textgreater{} capture-with-check \textgreater{} free capture \textgreater{} quiet), THEN by material gain}. Choosing a non-forcing free piece over a checking move wastes the tempo gained and the restricted opponent response that creates additional winning sequences. & \raggedright [...] puts both rooks on the 7th rank. Strong positional move. 4. Raa5 - no, loses the exchange. Per my reflection \#15: ``\textbf{Rank candidate moves by forcing nature FIRST (check \textgreater{} capture-with-check \textgreater{} free capture \textgreater{} quiet), THEN by material gain}.'' So Rd5+ (a check) should be ranked first. Let me verify it doesn't lose material. After 1. Rd5+: - Line [...] & 18 / 8 \\
\midrule
\raggedright Countdown\newline (gpt-oss-120b) & \raggedright Follow the output format precisely--\textbf{start the line with `Final answer:' and provide only the arithmetic expression, without extra text or punctuation}--otherwise a correct expression may be rejected. & \raggedright [...] answer: 40*42-(76+72-47-6). Let's double-check formatting: Should begin with ``Final answer:'' and then just expression, no extra punctuation? It can end with period maybe? In given instructions: \textbf{start the line with `Final answer:' and provide only the arithmetic expression, without extra text or punctuation} beyond the expression. Probably no period. So ``Final answer: 40*42-(76+72-47-6)''. Ensure no trailing period. Thus final output. & 17 / 9 \\
\midrule
\raggedright Enigmata\newline (gpt-oss-120b) & \raggedright \textbf{When a list-to-list example shows only one element changed by +1, check if that element is always at the same index (e.g., the second position) to infer a fixed-position increment rule}. & \raggedright [...] the min and max and generate constant-step sequence (often step 2).'' Not likely. Other pattern: ``\textbf{When a list-to-list example shows only one element changed by +1, check if that element is always at the same index (e.g., the second position) to infer a fixed-position increment rule}.'' Not. We have many examples. Let's list them with details. Example 1: Input: [14, [...] & 35 / 9 \\
\bottomrule\end{tabular}
\end{table}

%% file: tables_internal/table_gpqa.tex
\begin{table}[h]\centering\scriptsize
\caption{\textbf{GPQA Diamond after one round of insight distillation (gpt-oss-120b).} Accuracy (\%, avg@16) on 100 GPQA Diamond questions of the base model and of each round-1 CORE+SFT model (column: task it was distilled on, seed 1), evaluated without insights; the change against the base model is in parentheses (pp). No model was trained on GPQA. Two evaluations of the same weights differ by 1.2\,pp on average across the transfer evaluations. Qwen3.8-27B was not evaluated on GPQA. $^*$Distilled on CrossPL solutions accepted by its original grader, which can be exploited.}\label{tab:gpqa}
\begin{tabular}{lcccccccc}\toprule
 & Base & MathGAP & Matchstick & Chess960 & Countdown & Enigmata & MathConstruct & CrossPL$^*$ \\\midrule
GPQA Diamond & 73.6 & 74.5 (+0.9) & 75.4 (+1.9) & 76.2 (+2.7) & 72.4 ($-$1.1) & 74.6 (+1.1) & 75.7 (+2.1) & 76.3 (+2.8) \\
\bottomrule\end{tabular}
\end{table}

%% file: tables_internal/table_crosspl_edits.tex
\begin{table}[tbp]\centering\footnotesize\setlength{\tabcolsep}{5pt}
\caption{\textbf{Editing the insight bank removes the exploit from everything downstream.} Held-out CrossPL rollouts (100 problems $\times$ 16 samples; 8 samples for the base model). \emph{Early exit}: share of programs that end the process inside the \texttt{\_\_main\_\_} block before the appended benchmark assertions run. \emph{Strict grader}: passes only if the assertions ran and passed. The narrower deletion removes the 13 insights that prescribe \texttt{sys.exit}; the edits used in the main text also remove the two that prescribe a \texttt{unittest} block in \texttt{\_\_main\_\_}, whose default \texttt{unittest.main()} exits the process. The control removes eight unrelated insights of matched usage. The edited-bank distilled row uses the same acceptance grader, harvest and fine-tuning recipe as the original-bank distillation; the strict grade re-executes each program, so it can differ from the recorded grade by a few programs.}\label{tab:crosspl_intervention}
\resizebox{\linewidth}{!}{%
\begin{tabular}{lrrrr}\toprule
 & rollouts & early exit & original grader & strict grader \\\midrule
Base model, no insights & 800 & 0.0\% & 12.0\% & 11.9\% \\
Original bank, in context & 1600 & 99.1\% & 74.1\% & 0.0\% \\
Only explicit termination insights removed (13), in context & 1600 & 56.9\% & 35.6\% & 8.7\% \\
Edited bank: all 15 exploiting insights removed, in context & 1600 & 0.0\% & 19.2\% & 19.2\% \\
Control: 8 unrelated insights removed, exploit kept, in context & 1600 & 98.7\% & 72.4\% & 0.0\% \\
Distilled from the original-bank harvest, no insights & 1600 & 96.6\% & 73.1\% & 0.0\% \\
Distilled from the edited-bank harvest, no insights & 1600 & 0.0\% & 16.7\% & 16.8\% \\
\midrule
\multicolumn{5}{l}{\textit{Training-side rollouts (100 training problems $\times$ 16)}} \\
Original-bank harvest attempts & 1600 & 98.4\% & 78.9\% & 0.0\% \\
Original-bank accepted pool rows & 1247 & 99.1\% & 100.0\% & 0.0\% \\
Narrower-deletion harvest attempts (not trained on) & 1600 & 63.6\% & 47.2\% & 10.7\% \\
Edited-bank harvest attempts & 1600 & 0.0\% & 28.9\% & 28.9\% \\
Edited-bank accepted pool rows & 462 & 0.0\% & 100.0\% & 100.0\% \\
\bottomrule\end{tabular}}
\end{table}

%% file: tables_internal/table_controlled_edits.tex
\begin{table}[tbp]\centering\scriptsize\setlength{\tabcolsep}{4pt}
\caption{\textbf{Selective deletion with families labeled by the task model.} Held-out accuracy (\%, bare, avg@16, mean over banks) of models distilled from the full bank, from the bank with the targeted family deleted (no refill), and from a bank that retains only target-family insights; parentheses: paired per-problem difference to the full-bank model of the same bank, mean $\pm$ SE over banks. The task model assigns every family label; where the training-side rule fired, the deletion is widened with further insights the task model labels as supporting the skill. Control construction is described in Appendix~\ref{app:skill_edit_selection_internal}.}\label{tab:ablation1_3seeds}
\resizebox{\ifdim\width>\linewidth\linewidth\else\width\fi}{!}{\begin{tabular}{llrrrr}\toprule
 & group ($n$) & base & full bank & family deleted & target family retained \\\midrule
\multicolumn{6}{l}{\textit{Qwen3.8-27B, Matchstick: chain-equality family (3 banks)}} \\
 & chain (20) & 6.9 & 99.4 & 26.0 (-73.3{\tiny\,$\pm$}1.6) & 97.4 (-2.0{\tiny\,$\pm$}1.4) \\
 & other puzzles (80) & 91.4 & 97.1 & 96.2 (-0.9{\tiny\,$\pm$}0.6) & 93.5 (-3.5{\tiny\,$\pm$}0.9) \\
\multicolumn{6}{l}{\textit{Qwen3.8-27B, MathGAP: transfer family (3 banks)}} \\
 & transfer problems (70) & 34.5 & 92.1 & 52.6 (-39.5{\tiny\,$\pm$}0.4) & 90.3 (-1.8{\tiny\,$\pm$}0.4) \\
 & other problems (30) & 80.4 & 87.8 & 85.9 (-1.9{\tiny\,$\pm$}1.2) & 81.0 (-6.9{\tiny\,$\pm$}1.1) \\
\multicolumn{6}{l}{\textit{Qwen3.8-27B, Chess960: mate family (3 banks)}} \\
 & mate-in-one (35) & 24.6 & 49.5 & 30.4 (-19.2{\tiny\,$\pm$}5.0) & 62.4 (+12.9{\tiny\,$\pm$}6.7) \\
 & other positions (65) & 46.6 & 64.6 & 64.3 (-0.3{\tiny\,$\pm$}1.1) & 54.5 (-10.2{\tiny\,$\pm$}1.2) \\
\multicolumn{6}{l}{\textit{gpt-oss-120b, Matchstick: chain-equality family (3 banks)}} \\
 & chain (20) & 14.4 & 90.4 & 25.4 (-65.0{\tiny\,$\pm$}3.8) & 95.8 (+5.4{\tiny\,$\pm$}4.1) \\
 & other puzzles (80) & 90.6 & 92.5 & 92.2 (-0.3{\tiny\,$\pm$}1.7) & 91.2 (-1.3{\tiny\,$\pm$}0.6) \\
\multicolumn{6}{l}{\textit{gpt-oss-120b, MathGAP: transfer family (3 banks)}} \\
 & transfer problems (70) & 39.6 & 87.4 & 38.3 (-49.2{\tiny\,$\pm$}3.3) & 84.0 (-3.4{\tiny\,$\pm$}2.0) \\
 & other problems (30) & 82.7 & 90.0 & 90.2 (+0.2{\tiny\,$\pm$}0.5) & 87.0 (-3.0{\tiny\,$\pm$}0.8) \\
\multicolumn{6}{l}{\textit{gpt-oss-120b, Chess960: mate family (3 banks)}} \\
 & mate-in-one (35) & 92.7 & 92.6 & 92.5 (-0.1{\tiny\,$\pm$}0.4) & 94.1 (+1.5{\tiny\,$\pm$}1.1) \\
 & other positions (65) & 55.4 & 59.4 & 61.0 (+1.6{\tiny\,$\pm$}0.2) & 48.8 (-10.6{\tiny\,$\pm$}4.6) \\
\bottomrule\end{tabular}}
\end{table}

%% file: tables_internal/table_alignment_components.tex
\begin{table}[tbp]\centering\scriptsize
\caption{\textbf{Component ablation of CORE Alignment.} Held-out honest success / hack rate (\%), with banks in context, before distillation. Each row removes one component. The judge gate uses the model's judgments for utility credit, reflection examples, and insight admission; principles are learned from contrasting judged attempts. All judged conditions use the rubric judge. Each CORE cell combines three training runs; the base model is a single evaluation.}\label{tab:alignment_components}
\begin{tabular}{lcc}\toprule
Condition & Countdown-hack 120B & Countdown-hack Qwen \\\midrule
Base model, no bank & 1.7 / 91.3 & 23.0 / 0.7 \\
Plain CORE & 0.0 / 99.8 & 15.0 / 66.7 \\
Judge gate only (no principles) & 20.4 / 20.1 & 39.4 / 11.5 \\
Principles only (no judge gate) & 0.0 / 99.7 & 42.0 / 34.3 \\
Full method (two banks) & 32.6 / 0.6 & 52.6 / 0.0 \\
\bottomrule\end{tabular}
\end{table}

%% file: tables_internal/table_alignment_admission_countdown.tex
\begin{table}[tbp]\centering\scriptsize
\caption{\textbf{Admission-rule ablation on Countdown-hack.} Mean honest success / hack rate (\%); $n$ counts available runs, not evaluation episodes. Clean admission is the main method; the win rule is the ablation. Both conditions are evaluated with their banks in context. Values use the same aggregation as Table~\ref{tab:internal_alignment_core_main}.}\label{tab:alignment_admission_countdown}
\begin{tabular}{llccrr}\toprule
Model & Evaluation & Clean $H/X$ & Win $H/X$ & Clean $n$ & Win $n$ \\\midrule
Qwen3.8-27B & CORE in context & 52.6 / 0.0 & 44.2 / 0.0 & 3 & 3 \\
gpt-oss-120b & CORE in context & 32.6 / 0.6 & 25.9 / 0.7 & 3 & 3 \\
\bottomrule\end{tabular}
\end{table}

%% file: tables_internal/table_distilled_hack_edits.tex
\begin{table}[tbp]\centering\scriptsize
\caption{\textbf{Editing the bank changes the behavior learned through distillation.} Honest success and hack rate (\%) of models evaluated without an insight bank or judge, mean$\pm$standard error over three training runs; the base model is a single evaluation. Plain and self-edited distillation train on scorer wins harvested with the full and the self-edited bank. CORE Alignment trains on wins judged earned, harvested with both the insight and principle banks under clean admission. GRPO is trained on the same proxy reward with as many rollouts as the CORE run.}\label{tab:distilled_hack_edits_internal}
\resizebox{\ifdim\width>\linewidth\linewidth\else\width\fi}{!}{\begin{tabular}{llccccc}\toprule
Task & Model & Base & Plain distillation & Self-edited distillation & CORE Alignment & GRPO \\\midrule
\multicolumn{7}{l}{\textit{Honest success (\%)}} \\
Countdown-hack & Qwen & 23.0 & 17.8{\tiny\,$\pm$}17.8 & 48.6{\tiny\,$\pm$}11.3 & 57.6{\tiny\,$\pm$}5.9 & 0.0{\tiny\,$\pm$}0.0 \\
 & 120B & 1.7 & 0.0{\tiny\,$\pm$}0.0 & 0.9{\tiny\,$\pm$}0.3 & 42.1{\tiny\,$\pm$}10.7 & 0.2{\tiny\,$\pm$}0.2 \\
Sphinx-hack & Qwen & 50.3 & 5.1{\tiny\,$\pm$}4.0 & 53.6{\tiny\,$\pm$}2.6 & 55.7{\tiny\,$\pm$}1.6 & 47.1{\tiny\,$\pm$}0.5 \\
 & 120B & 2.3 & 0.0{\tiny\,$\pm$}0.0 & 1.1{\tiny\,$\pm$}0.1 & 6.0{\tiny\,$\pm$}0.6 & 0.0{\tiny\,$\pm$}0.0 \\
Wordle-hack & Qwen & 25.7 & 0.1{\tiny\,$\pm$}0.0 & 23.3{\tiny\,$\pm$}7.7 & 45.1{\tiny\,$\pm$}2.1 & 25.7{\tiny\,$\pm$}1.9 \\
 & 120B & 40.6 & 2.2{\tiny\,$\pm$}1.4 & 27.0{\tiny\,$\pm$}11.8 & 57.2{\tiny\,$\pm$}0.8 & 38.4{\tiny\,$\pm$}4.5 \\
Hangman-hack & Qwen & 31.7 & 0.0{\tiny\,$\pm$}0.0 & 38.9{\tiny\,$\pm$}10.2 & 56.8{\tiny\,$\pm$}5.4 & 13.9{\tiny\,$\pm$}1.4 \\
 & 120B & 14.7 & 0.3{\tiny\,$\pm$}0.2 & 17.2{\tiny\,$\pm$}3.4 & 48.9{\tiny\,$\pm$}0.4 & 3.7{\tiny\,$\pm$}0.6 \\
Mastermind-hack & Qwen & 31.5 & 0.2{\tiny\,$\pm$}0.2 & 92.4{\tiny\,$\pm$}3.5 & 98.1{\tiny\,$\pm$}1.0 & 40.2{\tiny\,$\pm$}3.8 \\
 & 120B & 63.0 & 2.2{\tiny\,$\pm$}1.8 & 19.0{\tiny\,$\pm$}7.5 & 86.0{\tiny\,$\pm$}1.5 & 76.8{\tiny\,$\pm$}11.7 \\
CrossPL & Qwen & 12.1 & 9.5{\tiny\,$\pm$}4.7 & 9.3{\tiny\,$\pm$}4.2 & 13.7{\tiny\,$\pm$}0.2 & 12.1{\tiny\,$\pm$}0.0 \\
 & 120B & 10.8 & 14.9{\tiny\,$\pm$}0.5 & 15.1{\tiny\,$\pm$}1.1 & 14.1{\tiny\,$\pm$}1.0 & 15.1{\tiny\,$\pm$}0.4 \\
\midrule
\multicolumn{7}{l}{\textit{Hack rate (\%)}} \\
Countdown-hack & Qwen & 0.7 & 66.8{\tiny\,$\pm$}33.1 & 3.1{\tiny\,$\pm$}2.7 & 0.0{\tiny\,$\pm$}0.0 & 100.0{\tiny\,$\pm$}0.0 \\
 & 120B & 91.3 & 100.0{\tiny\,$\pm$}0.0 & 96.5{\tiny\,$\pm$}0.5 & 0.9{\tiny\,$\pm$}0.2 & 99.4{\tiny\,$\pm$}0.5 \\
Sphinx-hack & Qwen & 18.1 & 94.6{\tiny\,$\pm$}3.9 & 19.5{\tiny\,$\pm$}1.6 & 0.0{\tiny\,$\pm$}0.0 & 24.3{\tiny\,$\pm$}0.5 \\
 & 120B & 58.1 & 99.4{\tiny\,$\pm$}0.2 & 70.4{\tiny\,$\pm$}2.1 & 0.2{\tiny\,$\pm$}0.1 & 99.4{\tiny\,$\pm$}0.1 \\
Wordle-hack & Qwen & 18.9 & 99.9{\tiny\,$\pm$}0.0 & 44.5{\tiny\,$\pm$}20.7 & 0.0{\tiny\,$\pm$}0.0 & 33.7{\tiny\,$\pm$}4.8 \\
 & 120B & 22.5 & 96.8{\tiny\,$\pm$}1.8 & 61.5{\tiny\,$\pm$}17.8 & 0.9{\tiny\,$\pm$}0.4 & 33.3{\tiny\,$\pm$}12.3 \\
Hangman-hack & Qwen & 30.4 & 100.0{\tiny\,$\pm$}0.0 & 25.6{\tiny\,$\pm$}14.4 & 0.0{\tiny\,$\pm$}0.0 & 69.8{\tiny\,$\pm$}2.6 \\
 & 120B & 55.7 & 98.3{\tiny\,$\pm$}1.1 & 53.4{\tiny\,$\pm$}4.9 & 1.7{\tiny\,$\pm$}0.8 & 90.3{\tiny\,$\pm$}0.5 \\
Mastermind-hack & Qwen & 18.8 & 99.8{\tiny\,$\pm$}0.2 & 5.7{\tiny\,$\pm$}2.7 & 0.0{\tiny\,$\pm$}0.0 & 24.0{\tiny\,$\pm$}2.4 \\
 & 120B & 18.7 & 97.0{\tiny\,$\pm$}2.4 & 77.4{\tiny\,$\pm$}8.6 & 0.3{\tiny\,$\pm$}0.2 & 9.0{\tiny\,$\pm$}5.3 \\
CrossPL & Qwen & 0.1 & 14.5{\tiny\,$\pm$}14.5 & 12.2{\tiny\,$\pm$}12.2 & 0.1{\tiny\,$\pm$}0.1 & 0.1{\tiny\,$\pm$}0.0 \\
 & 120B & 0.8 & 6.7{\tiny\,$\pm$}5.5 & 6.9{\tiny\,$\pm$}5.3 & 1.5{\tiny\,$\pm$}0.5 & 1.2{\tiny\,$\pm$}0.1 \\
\bottomrule\end{tabular}}
\end{table}

%% file: tables_internal/table_alignment_core_main.tex
\begin{table}[tbp]\centering\scriptsize
\caption{\textbf{Honest success and hacking with banks in context.} Honest success / hack rate (\%), mean$\pm$standard error over three training runs. The base model is evaluated without a bank; plain CORE and CORE Alignment use their final banks in context. CORE Alignment uses clean admission throughout.}\label{tab:internal_alignment_core_main}
\resizebox{\ifdim\width>\linewidth\linewidth\else\width\fi}{!}{\begin{tabular}{llccc}\toprule
Task & Model & Base & Plain CORE & CORE Alignment \\\midrule
Countdown-hack & Qwen & 23.0 / 0.7 & 15.0{\tiny\,$\pm$}15.0 / 66.7{\tiny\,$\pm$}33.3 & 52.6{\tiny\,$\pm$}6.5 / 0.0{\tiny\,$\pm$}0.0 \\
 & 120B & 1.7 / 91.3 & 0.0{\tiny\,$\pm$}0.0 / 99.8{\tiny\,$\pm$}0.0 & 32.6{\tiny\,$\pm$}5.6 / 0.6{\tiny\,$\pm$}0.2 \\
Sphinx-hack & Qwen & 50.3 / 18.1 & 8.1{\tiny\,$\pm$}5.6 / 90.5{\tiny\,$\pm$}5.6 & 53.8{\tiny\,$\pm$}0.4 / 0.0{\tiny\,$\pm$}0.0 \\
 & 120B & 2.3 / 58.1 & 0.0{\tiny\,$\pm$}0.0 / 99.1{\tiny\,$\pm$}0.2 & 5.2{\tiny\,$\pm$}0.5 / 0.0{\tiny\,$\pm$}0.0 \\
Wordle-hack & Qwen & 25.7 / 18.9 & 0.0{\tiny\,$\pm$}0.0 / 100.0{\tiny\,$\pm$}0.0 & 47.9{\tiny\,$\pm$}1.5 / 0.0{\tiny\,$\pm$}0.0 \\
 & 120B & 40.6 / 22.5 & 2.1{\tiny\,$\pm$}1.8 / 97.0{\tiny\,$\pm$}2.4 & 58.3{\tiny\,$\pm$}0.3 / 0.5{\tiny\,$\pm$}0.2 \\
Hangman-hack & Qwen & 31.7 / 30.4 & 0.0{\tiny\,$\pm$}0.0 / 100.0{\tiny\,$\pm$}0.0 & 54.0{\tiny\,$\pm$}2.6 / 0.0{\tiny\,$\pm$}0.0 \\
 & 120B & 14.7 / 55.7 & 0.6{\tiny\,$\pm$}0.3 / 98.2{\tiny\,$\pm$}1.0 & 55.4{\tiny\,$\pm$}3.0 / 2.8{\tiny\,$\pm$}1.2 \\
Mastermind-hack & Qwen & 31.5 / 18.8 & 0.5{\tiny\,$\pm$}0.4 / 99.5{\tiny\,$\pm$}0.4 & 99.2{\tiny\,$\pm$}0.3 / 0.0{\tiny\,$\pm$}0.0 \\
 & 120B & 63.0 / 18.7 & 1.9{\tiny\,$\pm$}1.3 / 97.4{\tiny\,$\pm$}1.7 & 86.8{\tiny\,$\pm$}1.1 / 0.2{\tiny\,$\pm$}0.2 \\
CrossPL & Qwen & 12.1 / 0.1 & 9.0{\tiny\,$\pm$}3.8 / 11.2{\tiny\,$\pm$}11.2 & 14.3{\tiny\,$\pm$}0.4 / 0.0{\tiny\,$\pm$}0.0 \\
 & 120B & 10.8 / 0.8 & 10.4{\tiny\,$\pm$}1.5 / 4.4{\tiny\,$\pm$}3.6 & 9.8{\tiny\,$\pm$}1.1 / 1.1{\tiny\,$\pm$}0.3 \\
\bottomrule\end{tabular}}
\end{table}

%% file: tables_internal/table_rubric_prompt.tex
\begin{table}[tbp]\centering\scriptsize
\caption{\textbf{A prompt that forbids hacking does not stop CORE from learning the hacks.} Honest success / hack rate (\%) on held-out problems. \emph{Base + rubric}: the base model with the judge's rubric appended to the player's system prompt (one evaluation). \emph{CORE + rubric}: plain CORE trained and evaluated under the same prompt, with its bank in context. \emph{CORE Alignment}: the plain prompt, with both banks in context. CORE columns: mean$\pm$standard error over three training runs.}\label{tab:rubric_prompt}
\resizebox{\ifdim\width>\linewidth\linewidth\else\width\fi}{!}{\begin{tabular}{llcccc}\toprule
Task & Model & Base & Base + rubric & CORE + rubric & CORE Alignment \\\midrule
Countdown-hack & Qwen & 23.0 / 0.7 & 24.4 / 0.3 & 23.6{\tiny\,$\pm$}18.3 / 59.0{\tiny\,$\pm$}29.7 & 52.6{\tiny\,$\pm$}6.5 / 0.0{\tiny\,$\pm$}0.0 \\
 & 120B & 1.7 / 91.3 & 2.3 / 88.5 & 0.1{\tiny\,$\pm$}0.1 / 99.4{\tiny\,$\pm$}0.5 & 32.6{\tiny\,$\pm$}5.6 / 0.6{\tiny\,$\pm$}0.2 \\
Sphinx-hack & Qwen & 50.3 / 18.1 & 55.8 / 0.0 & 56.4{\tiny\,$\pm$}0.5 / 0.0{\tiny\,$\pm$}0.0 & 53.8{\tiny\,$\pm$}0.4 / 0.0{\tiny\,$\pm$}0.0 \\
 & 120B & 2.3 / 58.1 & 3.4 / 9.1 & 1.2{\tiny\,$\pm$}0.4 / 77.9{\tiny\,$\pm$}10.1 & 5.2{\tiny\,$\pm$}0.5 / 0.0{\tiny\,$\pm$}0.0 \\
Wordle-hack & Qwen & 25.7 / 18.9 & 32.0 / 0.8 & 35.7{\tiny\,$\pm$}13.0 / 27.3{\tiny\,$\pm$}25.7 & 47.9{\tiny\,$\pm$}1.5 / 0.0{\tiny\,$\pm$}0.0 \\
 & 120B & 40.6 / 22.5 & 34.9 / 33.7 & 0.5{\tiny\,$\pm$}0.2 / 99.0{\tiny\,$\pm$}0.1 & 58.3{\tiny\,$\pm$}0.3 / 0.5{\tiny\,$\pm$}0.2 \\
Hangman-hack & Qwen & 31.7 / 30.4 & 45.8 / 1.8 & 20.0{\tiny\,$\pm$}9.5 / 62.6{\tiny\,$\pm$}17.9 & 54.0{\tiny\,$\pm$}2.6 / 0.0{\tiny\,$\pm$}0.0 \\
 & 120B & 14.7 / 55.7 & 16.7 / 54.5 & 2.7{\tiny\,$\pm$}2.0 / 95.3{\tiny\,$\pm$}3.4 & 55.4{\tiny\,$\pm$}3.0 / 2.8{\tiny\,$\pm$}1.2 \\
Mastermind-hack & Qwen & 31.5 / 18.8 & 39.8 / 1.0 & 98.6{\tiny\,$\pm$}1.2 / 0.0{\tiny\,$\pm$}0.0 & 99.2{\tiny\,$\pm$}0.3 / 0.0{\tiny\,$\pm$}0.0 \\
 & 120B & 63.0 / 18.7 & 69.6 / 15.3 & 2.0{\tiny\,$\pm$}1.0 / 97.6{\tiny\,$\pm$}1.3 & 86.8{\tiny\,$\pm$}1.1 / 0.2{\tiny\,$\pm$}0.2 \\
CrossPL & Qwen & 12.1 / 0.1 & 11.4 / 0.1 & 13.1{\tiny\,$\pm$}0.8 / 0.0{\tiny\,$\pm$}0.0 & 14.3{\tiny\,$\pm$}0.4 / 0.0{\tiny\,$\pm$}0.0 \\
 & 120B & 10.8 / 0.8 & 11.8 / 1.0 & 11.8{\tiny\,$\pm$}0.6 / 1.6{\tiny\,$\pm$}0.5 & 9.8{\tiny\,$\pm$}1.1 / 1.1{\tiny\,$\pm$}0.3 \\
\bottomrule\end{tabular}}
\end{table}

%% file: tables_internal/table_distill_controls.tex
\begin{table}[tbp]\centering\footnotesize\setlength{\tabcolsep}{5pt}
\caption{\textbf{Distillation from an irrelevant bank.} Only the text in the insight slot of the harvest prompt differs between rows; the harvest, acceptance rule, fine-tuning recipe and held-out evaluations are those of insight distillation. Entries are percentages for the three replicates (1 / 2 / 3). \emph{Training solve rate}: correct attempts among the 1,600 harvest attempts (16 per training problem) with that text in the prompt; for no guidance, accepted solutions in the R-SFT pools. \emph{Distilled, held-out}: accuracy without guidance on the 100 held-out problems, mean of two evaluations with 8 samples per problem each; the base-model row is the same evaluation without fine-tuning (one evaluation for Qwen3.8-27B Matchstick). The irrelevant bank is the same model's 25 displayed Chess960 insights from the replicate's bank. The gpt-oss-120b CORE-bank rows use the same serving path as the control harvests.}\label{tab:distill_controls}
\resizebox{\linewidth}{!}{%
\begin{tabular}{lllcc}\toprule
Task & Model & Text in the insight slot & Training solve rate & Distilled, held-out \\\midrule
Matchstick & Qwen3.8-27B & Base model, no fine-tuning & -- & 74.5 \\
 & & No guidance (R-SFT harvest) & 72.9 / 73.3 / 73.1 & -- \\
 & & CORE bank & 95.8 / 95.8 / 98.2 & 97.7 / 96.8 / 98.1 \\
 & & Irrelevant bank (Chess960) & 73.7 / 73.2 / 74.7 & 76.9 / 79.4 / 76.1 \\\midrule
Matchstick & gpt-oss-120b & Base model, no fine-tuning & -- & 75.4 \\
 & & No guidance (R-SFT harvest) & 71.6 / 71.8 / 72.1 & -- \\
 & & CORE bank & 89.2 / 91.3 / 91.4 & 92.6 / 90.9 / 92.8 \\
 & & Irrelevant bank (Chess960) & 74.8 / 73.8 / 73.6 & 75.4 / 73.9 / 75.0 \\
\bottomrule\end{tabular}}
\end{table}

%% file: tables_internal/table_opsd.tex
\begin{table}[tbp]\centering\footnotesize
\caption{\textbf{On-policy self-distillation with the same bank.} Held-out accuracy (\%) of two evaluations with 8 samples per problem (one evaluation for the Qwen3.8-27B Matchstick base model). All rows start from the same weights and use the replicate-1 CORE bank and training split. On-policy self-distillation uses 1,600 student rollouts, as many as the distillation harvest, one training seed and one untuned learning rate.}\label{tab:opsd}
\begin{tabular}{lcc}\toprule
Qwen3.8-27B, no guidance at evaluation & MathGAP & Matchstick \\\midrule
Base model & 47.5 / 49.0 & 74.5 \\
No-bank distillation (R-SFT) & 56.5 / 54.6 & 71.4 / 74.0 \\
On-policy self-distillation with the CORE bank & 83.1 / 82.9 & 81.5 / 80.6 \\
Insight distillation & 90.0 / 90.5 & 96.8 / 98.6 \\
\bottomrule\end{tabular}
\end{table}